\documentclass[letterpaper]{article}
\usepackage{aaai2027}
\usepackage[hyphens]{url}
\usepackage{graphicx}
\usepackage{natbib}
\usepackage{caption}
\usepackage{booktabs}
\usepackage{array}
\usepackage{amsmath,amssymb}
\DeclareMathOperator*{\argmax}{argmax}
\DeclareMathOperator{\LN}{LN}
\DeclareMathOperator{\SelfAttn}{SelfAttn}
\DeclareRobustCommand{\inlinemath}[1]{%
  {%
    \fontsize{8.8pt}{10pt}\selectfont
    \thinmuskip=3mu
    \medmuskip=4mu
    \thickmuskip=5mu
    \ensuremath{#1}%
  }%
}
\newcommand{\displaymathspacing}{%
  \thinmuskip=3mu
  \medmuskip=4mu
  \thickmuskip=5mu
}
\AtBeginDocument{%
  \everydisplay=\expandafter{\the\everydisplay\displaymathspacing}%
}

\newcommand{\perfline}[2]{#1{\footnotesize\(\pm#2\)}}
\newcommand{\bperfline}[2]{\textbf{#1{\footnotesize\(\pm#2\)}}}

\newcommand{\deltaperf}[2]{\mbox{#1\,(#2)}}
\title{PACT: Pre-Action Conditioned with Team Attention for Open Ad Hoc Teamwork}
\author{
    QingSong Shi\textsuperscript{\rm 1,2,3}\equalcontrib,
    Qinglin Wang\textsuperscript{\rm 1,2,3}\equalcontrib\corresponding,
    Shenghua Li\textsuperscript{\rm 1,2,3},
    Qingyang Zhang\textsuperscript{\rm 1,2,3},
    Tiejun Li\textsuperscript{\rm 3}
}
\affiliations{
    \textsuperscript{\rm 1}Equipment Test and Evaluation Laboratory of Field Effect Test, National University of Defense Technology\\
    \textsuperscript{\rm 2}Laboratory of Digitizing Software for Frontier Equipment, National University of Defense Technology\\
    \textsuperscript{\rm 3}National Key Laboratory of Parallel and Distributed Computing, National University of Defense Technology\\
    Changsha 410073, China \quad wangqinglin@nudt.edu.cn \quad shiqingsong@nudt.edu.cn
}

\begin{document}
\maketitle

\begin{abstract}
Open ad hoc teamwork requires an autonomous agent to cooperate with unfamiliar teammates without prior joint training. Under partial observability, the agent must infer team information from local observations while the active team changes in size or type. 
Existing methods improve team-state inference, but how effectively the inferred information is converted into coordination remains unclear. Our analysis of representative existing methods reveals a counterintuitive empirical phenomenon: improved team-state inference can coincide with lower test return across observation scopes. This evidence motivates a shift from what is inferred to how inferred information is organized. We therefore propose a new coordination model:  Pre-Action Conditioned Team Attention for Coordination (PACT). Many existing methods use one representation to jointly encode the inferred state and the information required to evaluate all actions. PACT instead conditions attention on each action over the inferred state, producing an action-conditioned coordination representation for each action. This design provides greater representational capacity for each action.
Experiments across three environments, two open-team settings, and multiple observation scopes show that PACT outperforms baselines in most tested settings. Ablations and representation analyses support its design, while cross-method experiments show that PACT benefits diverse coordination methods across multiple settings.
\end{abstract}


\begin{figure*}[t]
\centering
\includegraphics[width=\linewidth]{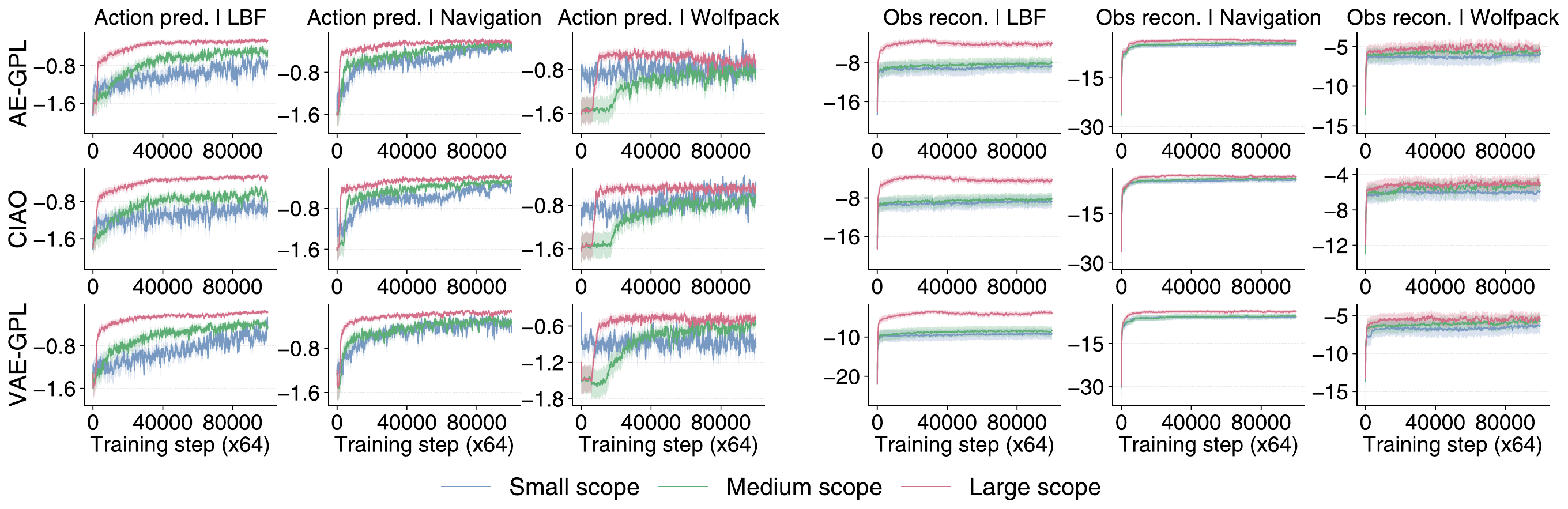}
\caption{Team-state inference under the team-size shift setting; team-type shift results are in {Appendix~\ref{app:diagnostic}}. Left: Action-prediction log probability, which measures the accuracy of predicting teammate actions. Right: Observation-reconstruction log probability, which measures observation reconstruction accuracy. Within each block, rows denote methods, columns denote environments, and curves denote observation scopes. Higher values are better. Curves are averaged across 8 seeds.}
\label{fig:motivation_recon}
\end{figure*}

\begin{figure}[t]
\centering
\includegraphics[width=0.98\columnwidth]{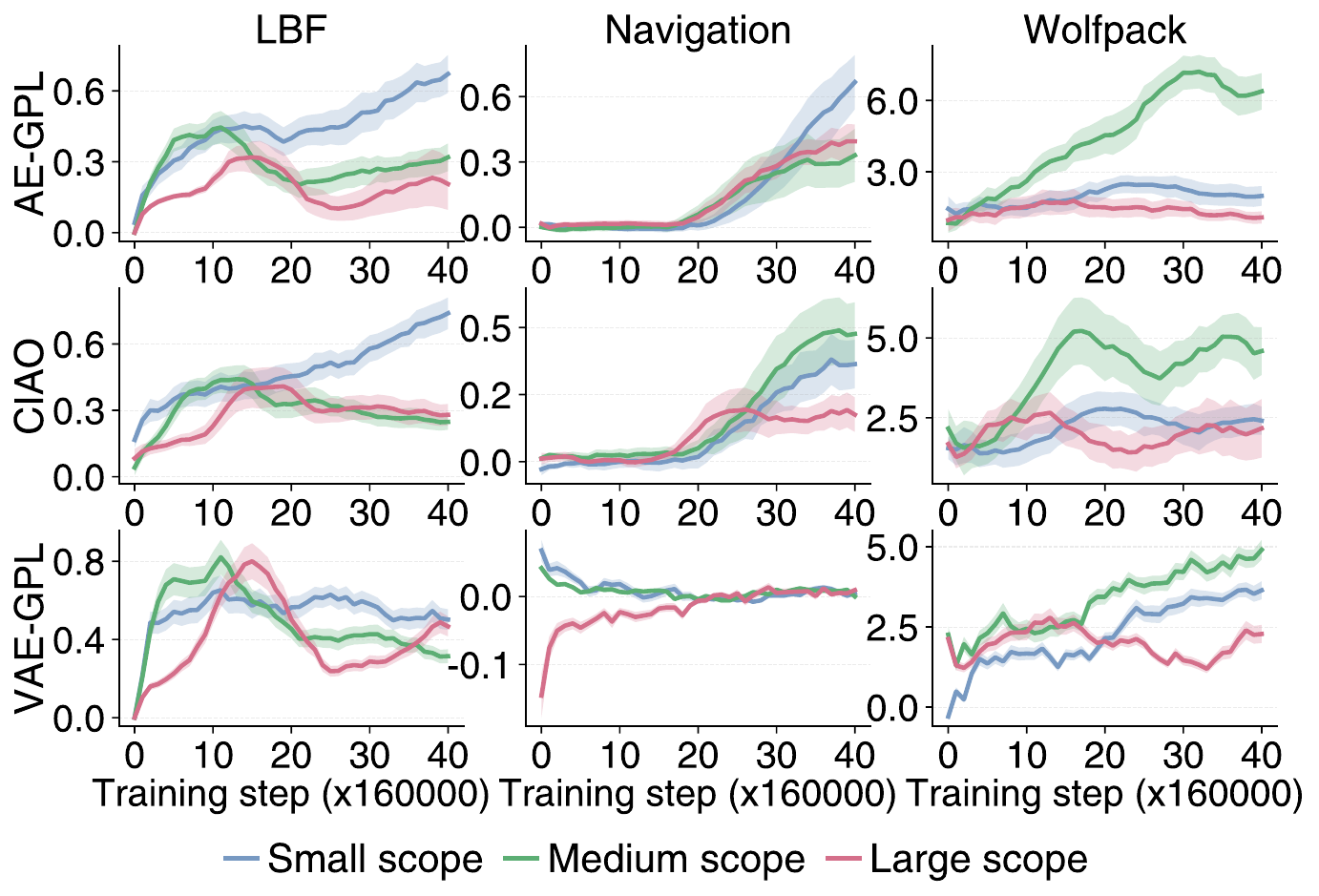}
\caption{Average test return under the team-size shift setting; team-type shift results are  in {Appendix~\ref{app:diagnostic}}. Rows denote methods, columns denote environments, and curves denote observation scopes. Higher values are better. All curves are averaged across 8 seeds.}
\label{fig:motivation_perf_placeholder}
\end{figure}
\section{Introduction}
Autonomous agents are increasingly deployed in environments where they must cooperate with unfamiliar teammates on the fly. In search-and-rescue scenarios, for example, deployed robots may need to interact with robots from other laboratories or manufacturers without access to a shared coordination protocol or prior joint training \citep{barrett2015cooperating}. In game AI and human-agent interaction, virtual agents are often required to assist human players or previously unseen collaborators whose behaviors vary substantially across episodes \citep{stone2010adhoc}. This problem is known as ad hoc teamwork (AHT). It becomes more difficult in open-team settings, where the number and types of active teammates may change over time \citep{mirsky2022survey,rahman2021opengpl,rahman2023gpl}. The challenge is further amplified under partial observability, where the ego agent must coordinate from local observations rather than global team-state information \citep{gu2022odits,ribeiro2022assist,ribeiro2023friends}. This is the partially observable open ad hoc teamwork problem studied in this paper.

A central challenge in this setting is to infer team-state information relevant to coordination from local observations and translate it into action values under changing team composition. Prior work has addressed different parts of this pipeline. ODITS and ASSIST infer latent teamwork or task variables under partial observability \citep{gu2022odits,ribeiro2022assist}. GPL and PO-GPL use graph representations and belief reconstruction for open teams \citep{rahman2021opengpl,rahman2023gpl}. Open-OTAF and CIAO further improve dynamic team-state modeling and open-team value learning \citep{sun2025openotaf,wang2024ciao}. These methods have advanced both team-state inference and coordination learning. However, they are often analyzed under fixed observation scopes. This leaves an important question underexplored: when the observation scope changes, how are team-state inference and coordination performance jointly affected?

A diagnostic analysis examines three closely related methods: {AE-GPL} and {VAE-GPL}, two PO-GPL variants, and the game-theoretic {CIAO} method \citep{rahman2023gpl,wang2024ciao}. These methods are tested across observation scopes in LBF, Navigation, and Wolfpack. The analysis considers a team-size shift in the number of active agents and a team-type shift in the mixture of teammate policies between training and testing. The diagnostic figures report the team-size shift results and team-type shift results are in {Appendix~\ref{app:diagnostic}}. To examine whether inaccurate team-state inference could explain limited gains in test return at broader scopes, we compare action-prediction and observation-reconstruction log probabilities \citep{rahman2023gpl}. Figure~\ref{fig:motivation_recon} shows that both metrics generally improve with broader observation scopes for all three baselines. In contrast, Figure~\ref{fig:motivation_perf_placeholder} shows that broader observations yield similar or lower test returns in several settings. Together, these results reveal \textbf{a counterintuitive phenomenon: improved team-state inference does not guarantee better coordination.} This does not imply that broader observations are inherently harmful. Instead, the results suggest that a key bottleneck may lie in how inferred information is organized and used for action evaluation.

This work mitigates this bottleneck based on a simple observation: in soccer, a ball carrier who evaluates a through pass may prioritize the winger's run and relative position. The same player who evaluates a cross may focus more on the striker's position in the box and nearby support. If the player evaluates a back pass, the safety of the reset option may become more important. The team-state is unchanged, but different actions highlight \textbf{different aspects of that state that matter for coordination.}

Motivated by this observation, we propose \textbf{PACT} (Pre-Action Conditioned Team Attention for Coordination). Many existing methods use one representation to jointly encode the inferred state and the information required to evaluate all actions. PACT instead injects each action before attention aggregation, allowing it to guide the organization of inferred team information. This produces an action-conditioned coordination representation while using the same attention parameters for each action. This design provides greater representational capacity for each action and mitigates this bottleneck. Main results across three environments, two open-team settings, and multiple observation scopes show that {PACT} outperforms the baselines in most settings. Ablations and representation analyses support the roles of pre-action conditioning and team attention. Cross-method experiments show that PACT benefits diverse coordination methods across multiple settings.
Overall, the main contributions of this work are as follows:
  \begin{itemize}
      \item An empirical analysis across observation scopes reveals
      that improved team-state inference does not consistently yield
      better coordination, highlighting information organization as a
      key performance bottleneck.
      \item  A new coordination model, {PACT}, injects each action
      before self-attention and organizes inferred team information
      into a corresponding action-conditioned coordination
      representation. This design provides greater representational
      capacity while sharing model parameters across actions.
      \item Experiments across three environments and two open-team
      settings show improvements in most tested settings. Ablations,
      representation analyses, and cross-method integrations further
      support the design and its generality.
  \end{itemize}

\begin{figure*}[t]
\centering
\includegraphics[width=\textwidth]{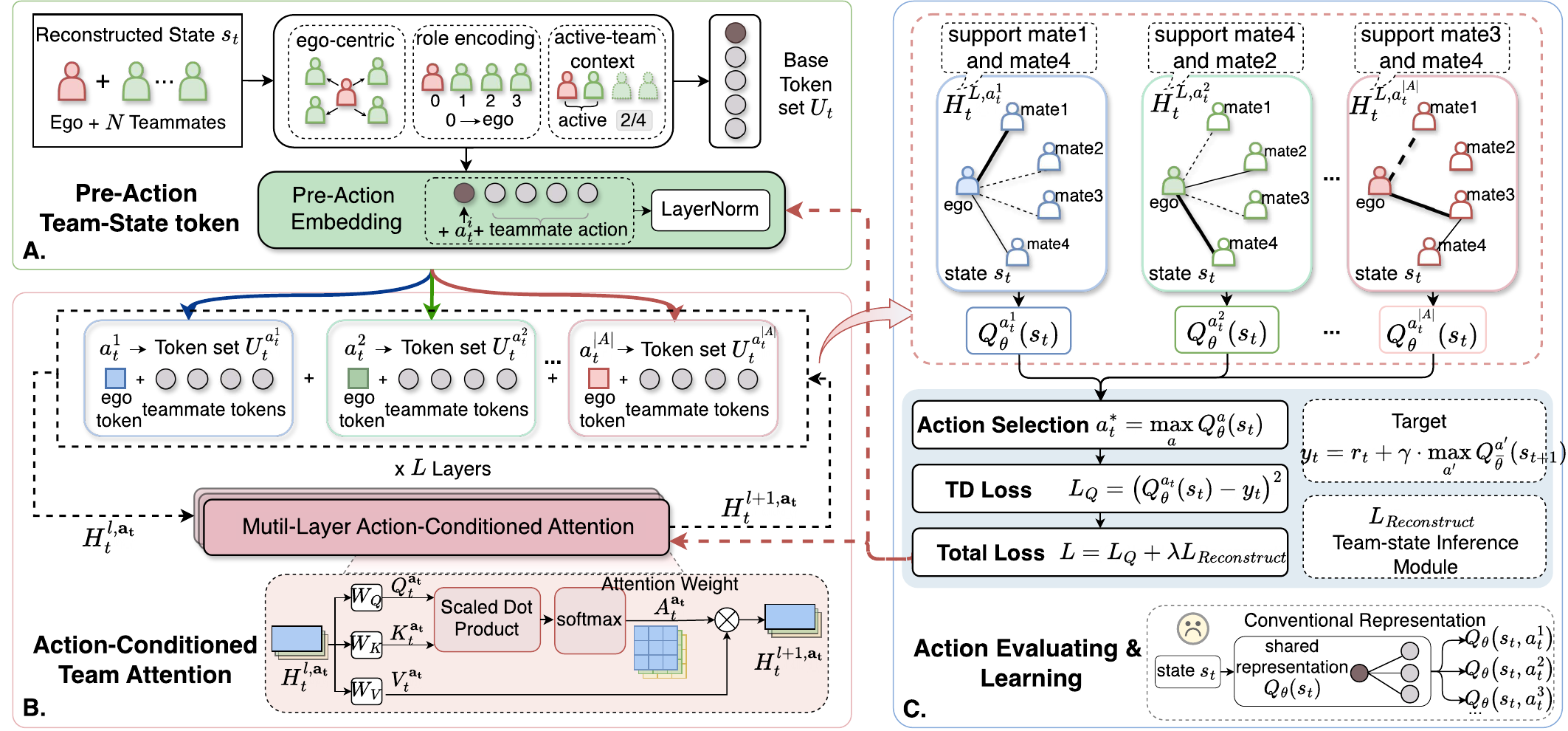}
\caption{Overview of {PACT}. (A) Pre-Action Team-State Tokens constructs ego-centric tokens and injects ego-action and teammate-action information before aggregation. (B) Action-Conditioned Team Attention uses shared multi-layer self-attention to produce one action-conditioned coordination representation for each ego action. (C) Action Evaluation and Learning predicts action values and optimizes the training objective. Here, \inlinemath{a_t^i} is the \inlinemath{i}-th of \inlinemath{|\mathcal{A}|} candidate ego actions. The symbols \inlinemath{U}, \inlinemath{H}, and \inlinemath{Q} denote its pre-action token set, final coordination representation after \inlinemath{L} self-attention layers, and action value, respectively.}
\label{fig:method_overview}
\end{figure*}

\section{Related Work}

\subsection{Ad Hoc Teamwork}
Early AHT methods modeled teammate uncertainty through roles, types, and task hypotheses \citep{stone2010adhoc,genter2011role,melo2016task,barrett2017plastic}. Later work learned teammate representations to support online adaptation \citep{chen2020aateam,xing2021typefree,yourdshahi2022estimators,ribeiro2023teamster}. Under partial observability, ODITS and ASSIST infer latent teamwork situations or hidden teammate and task information from local histories \citep{gu2022odits,ribeiro2022assist}. For open teams, GPL and PO-GPL combine graph representations with belief reconstruction, while Open-OTAF, CIAO, and N-Agent AHT address dynamic team modeling, coordination, and scalability \citep{rahman2021opengpl,rahman2023gpl,sun2025openotaf,wang2024ciao,wang2024naht}. These methods advance inference and coordination under teammate uncertainty, but their evaluations generally hold the observation scope fixed. The relationship between available observational evidence and coordination performance across observation scopes therefore remains less examined.

\subsection{Coordination Modeling}
Coordination models structure how information about multiple agents is converted into action values. In cooperative MARL, VDN, QMIX, QTRAN, and QPLEX factorize joint values, whereas coordination-graph methods represent agent interactions through explicit or learned graphs \citep{vdn,qmix,qtran,qplex,dcg,dicg,gacg}. Open-team methods extend these structures to variable team composition: GPL employs pairwise value factorization, CIAO introduces cooperative-game-theoretic regularization, and Open-OTAF models dynamic relations with heterogeneous graph attention \citep{rahman2021opengpl,rahman2023gpl,wang2024ciao,sun2025openotaf}. Despite these different structures, methods most closely related to this work first derive an action-shared coordination representation from the inferred team-state and then evaluate actions from it. This mechanism limits how the action under evaluation can shape the organization of team information.

\subsection{Attention-Based Coordination}
Attention mechanisms selectively aggregate relevant information and model dependencies among representations \citep{bahdanau2015attention,vaswani2017attention}. In multi-agent learning, MAAC uses attention in centralized critics to select information from other agents \citep{iqbal2019maac}. AATEAM uses attention to estimate teammate relevance for ad hoc adaptation \citep{chen2020aateam}. UPDeT uses self-attention to decouple policy outputs according to observed agents and task objects, whereas Multi-Agent Transformer represents cooperative action generation as an autoregressive sequence \citep{updet,mat}. Attention also supports the aggregation of agent-specific information in multi-agent world models \citep{decentralized_transformer_marl}. These studies establish attention as a flexible operator for selective interaction modeling over variable agent sets.

\section{Method}
\subsection{Problem Formulation}
We formulate partially observable open ad hoc teamwork as a Dec-POMDP with a variable active team, denoted by
\inlinemath{\mathcal{M}=(\mathcal{I},\mathcal{S},\mathcal{A},\Omega,\mathcal{T},\mathcal{O},\mathcal{R},\gamma)}.
Here \inlinemath{\mathcal{I}=\{0,1,\dots,N_{\max}-1\}} is the set of potential agent slots. Let \inlinemath{i\in\mathcal{I}} denote the ego agent. The implementation assigns \inlinemath{i=0}. At time \inlinemath{t}, only a subset \inlinemath{\mathcal{I}_t\subseteq\mathcal{I}} is active. The open-team setting allows both \inlinemath{|\mathcal{I}_t|} and teammate types to change across episodes and over time.

The symbol \inlinemath{\mathcal{S}} denotes the global state space, and \inlinemath{s_t\in\mathcal{S}} is the global state at time \inlinemath{t}. For each slot \inlinemath{j\in\mathcal{I}}, \inlinemath{\mathcal{A}_j\in\mathcal{A}} is its action space and \inlinemath{\Omega_j \in \Omega} is its observation space. Each active agent \inlinemath{j\in\mathcal{I}_t} selects an action \inlinemath{a_{t,j}\in\mathcal{A}_j}. The joint action is
\inlinemath{\boldsymbol{a}_t=(a_{t,j})_{j\in\mathcal{I}_t}\in\mathcal{A}(\mathcal{I}_t)}, where \inlinemath{\mathcal{A}(\mathcal{I}_t)=\prod_{j\in\mathcal{I}_t}\mathcal{A}_j}.
The transition kernel is \inlinemath{\mathcal{T}:\mathcal{S}\times\mathcal{A}(\mathcal{I}_t)\to\Delta(\mathcal{S})}, where \inlinemath{\Delta(\cdot)} denotes a probability simplex. The next state is sampled as \inlinemath{s_{t+1}\sim\mathcal{T}(\cdot\mid s_t,\boldsymbol{a}_t)}. The observation kernel \inlinemath{\mathcal{O}} generates a local observation \inlinemath{o_{t+1,j}\in\Omega_j} for each active agent from the next state and joint action.
The reward function is \inlinemath{\mathcal{R}:\mathcal{S}\times\mathcal{A}(\mathcal{I}_t)\to\mathbb{R}}, and the shared reward is \inlinemath{r_t=\mathcal{R}(s_t,\boldsymbol{a}_t)}. The discount factor is \inlinemath{\gamma\in[0,1)}.

The ego agent does not have direct access to \inlinemath{s_t}. It acts from its local history \inlinemath{h_{t,i}=(o_{1,i},a_{1,i},\dots,a_{t-1,i},o_{t,i})\in\mathcal{H}_i}, where \inlinemath{\mathcal{H}_i} is the ego history space. Its policy is \inlinemath{\pi_i:\mathcal{H}_i\to\Delta(\mathcal{A}_i)}, and \inlinemath{a_{t,i}\sim\pi_i(\cdot\mid h_{t,i})}. Teammate policies are denoted by \inlinemath{\boldsymbol{\pi}_{-i}} and are unknown to the ego agent. The objective is to learn \inlinemath{\pi_i} that maximizes
\[
\mathbb{E}_{\pi_i,\boldsymbol{\pi}_{-i},\mathcal{T},\mathcal{O}}
\left[\sum_{t=1}^{T}\gamma^{t-1}r_t\right],
\]
where the expectation is over the ego policy, teammate policies, transitions, and observations.

PACT does not prescribe a specific team-state inference module. It assumes a common interface that provides inferred slot representations at each time step, denoted by \inlinemath{\hat{\boldsymbol{s}}_t=(\hat{s}_{t,j})_{j\in\mathcal{I}}}, where \inlinemath{\hat{s}_{t,j}\in\mathcal{Z}_S} is the inferred representation of slot \inlinemath{j} and \inlinemath{\mathcal{Z}_S} is its representation space. PACT specifies how \inlinemath{\hat{\boldsymbol{s}}_t} is organized for action evaluation, allowing the same coordination model to interface with different team-state inference modules.

\subsection{Pre-Action Team-State Tokens}
PACT first converts inferred team-state information \inlinemath{\hat{\boldsymbol{s}}_t} into one token for each potential agent slot.

A shared encoder maps each slot representation \inlinemath{\hat{s}_{t,j}} into a common space as \inlinemath{z_{t,j}=\phi_s(\hat{s}_{t,j})}. The ego-centric feature \inlinemath{x_{t,j}=[z_{t,i};z_{t,j}]} is then mapped to a base token \inlinemath{u_{t,j}}. Role encoding distinguishes the ego agent from teammates, a team-size context summarizes the active composition, and a mask excludes inactive or padded slots.

Let \inlinemath{E(\cdot)} be a learnable action embedding. For each ego action \inlinemath{\hat{a}_{t,i}\in\mathcal{A}_i}, its embedding is injected into the ego token before attention aggregation:
\[
\tilde{u}_{t,i}^{\hat{a}_{t,i}}
=\LN\left(u_{t,i}+E(\hat{a}_{t,i})\right).
\]
Current teammate actions are unavailable when the ego action is selected. To align training and testing, all teammate tokens use inferred action features in both phases.
For each teammate slot \inlinemath{j\neq i}, \inlinemath{\phi_a} maps its inferred information to a teammate-action feature \inlinemath{\bar{a}_{t,j}=\phi_a(\hat{s}_{t,j})}. 
The resulting teammate token is
\[
\tilde{u}_{t,j}=\LN\left(u_{t,j}+\bar{a}_{t,j}\right),
\quad j\neq i.
\]
The token set for each ego action is
\[
U_t^{\hat{a}_{t,i}}
=
[\tilde{u}_{t,i}^{\hat{a}_{t,i}},
(\tilde{u}_{t,j})_{j\in\mathcal{I}\setminus\{i\}}],
\quad \forall\hat{a}_{t,i}\in\mathcal{A}_i.
\]

\subsection{Action-Conditioned Team Attention}
Each action-conditioned token set is processed by a single \inlinemath{L}-layer self-attention network.

For action \inlinemath{\hat{a}_{t,i}}, the input is initialized as \inlinemath{H_t^{0,\hat{a}_{t,i}}=U_t^{\hat{a}_{t,i}}}. Each layer \inlinemath{\ell=0,\dots,L-1} computes
\[
H_t^{\ell+1,\hat{a}_{t,i}}
=
\SelfAttn\left(H_t^{\ell,\hat{a}_{t,i}},m_t\right),
\]
where \inlinemath{m_t} masks inactive or padded slots. Each layer contains masked multi-head self-attention, residual connections, layer normalization, and a feed-forward network. The same layer parameters, including the query, key, and value projection matrices, are used for all actions. Because each input token set encodes the evaluated action, the same projections produce action-conditioned queries, keys, values, and attention weights. 

Once the PACT configuration is specified, its parameter count does not increase proportionally with the number of candidate actions. All action-conditioned token sets are stacked along the batch dimension and processed in one batched forward pass. This avoids action-specific networks, although computation and activation memory scale linearly with the number of enumerated actions; empirical efficiency is in {Appendix~\ref{app:efficiency}}.

\begin{table*}[t]
\centering
\small
\renewcommand{\arraystretch}{1.18}
\setlength{\tabcolsep}{3.2pt}
\begin{tabular*}{\textwidth}{l@{\hspace{0.4em}}c@{\extracolsep{\fill}}cc@{\hspace{0.6em}}ccc@{\hspace{0.6em}}ccc}
\toprule
 & \multicolumn{3}{c}{LBF} & \multicolumn{3}{c}{Navigation} & \multicolumn{3}{c}{Wolfpack} \\
\cmidrule(lr){2-4}\cmidrule(lr){5-7}\cmidrule(l){8-10}
Method
& small & medium & large
& small & medium & large
& small & medium & large \\
\midrule
\textbf{AE-PACT}
& \bperfline{1.73}{0.23} & \bperfline{2.57}{0.37} & \bperfline{2.97}{0.43}
& \bperfline{0.13}{0.23} & \bperfline{0.23}{0.34} & \bperfline{0.28}{0.22}
& \perfline{4.42}{0.28} & \bperfline{23.55}{3.47} & \bperfline{28.16}{3.19}
\\
AE-GPL
& \perfline{1.09}{0.30} & \perfline{1.14}{0.31} & \perfline{1.99}{0.96}
& \perfline{-0.26}{0.22} & \perfline{-0.16}{0.28} & \perfline{0.05}{0.11}
& \perfline{0.48}{1.67} & \perfline{1.09}{3.16} & \perfline{0.55}{1.80}
\\
VAE-GPL
& \perfline{0.98}{0.24} & \perfline{1.92}{0.29} & \perfline{2.29}{0.33}
& \perfline{0.03}{0.01} & \perfline{-0.04}{0.01} & \perfline{0.00}{0.00}
& \perfline{0.09}{0.01} & \perfline{0.96}{0.16} & \perfline{2.82}{1.06}
\\
CIAO
& \perfline{1.36}{0.46} & \perfline{1.47}{0.27} & \perfline{2.93}{1.02}
& \perfline{0.04}{0.04} & \perfline{0.14}{0.27} & \perfline{-0.12}{0.17}
& \perfline{0.66}{1.10} & \perfline{1.41}{1.64} & \perfline{0.63}{1.71}
\\
DRQN
& \perfline{1.54}{0.53} & \perfline{2.31}{0.51} & \perfline{2.06}{0.44}
& \perfline{0.07}{0.02} & \perfline{-0.03}{0.01} & \perfline{0.19}{0.04}
& \perfline{3.23}{0.72} & \perfline{12.90}{2.79} & \perfline{17.31}{3.62}
\\
PPO
& \perfline{0.96}{0.38} & \perfline{2.34}{0.58} & \perfline{2.85}{0.94}
& \perfline{0.10}{0.02} & \perfline{-0.02}{0.01} & \perfline{0.11}{0.03}
& \bperfline{9.84}{4.27} & \perfline{11.88}{2.90} & \perfline{15.67}{3.95} \\
\bottomrule
\end{tabular*}
\caption{Average test return under the team-type shift setting across environments and observation scopes. Small, Medium, and Large correspond to \(\{1,2,8\}\) for LBF, \(\{1,2,4\}\) for Navigation, and \(\{1,3,5\}\) for Wolfpack. Each result uses the checkpoint with the highest mean training return across 8 seeds and reports its corresponding mean test return with 95\% confidence bounds. Bold indicates the highest reported mean test return.}
\label{tab:team_type_main_placeholder}
\end{table*}

\subsection{Action Evaluation and Learning}
Each ego action is assigned a value \inlinemath{Q_{\theta}^{\hat{a}_{t,i}}(\hat{\boldsymbol{s}}_t)} from \inlinemath{H_{t}^{L,\hat{a}_{t,i}}}. The superscript identifies the conditioned action, while the attention network and value head use the same parameters \inlinemath{\theta} for all actions. Action selection follows
\[
a_{t,i}^{\star}
=\argmax_{\hat{a}_{t,i}\in\mathcal{A}_i}
Q_{\theta}^{\hat{a}_{t,i}}(\hat{\boldsymbol{s}}_t).
\]
Consider two candidate actions \inlinemath{\hat{a},\hat{a}'\in\mathcal{A}_i} that require the same teammate relations. PACT can represent this equivalence by assigning them identical action embeddings:
\[
E(\hat{a})=E(\hat{a}')
\implies
U_t^{\hat{a}}=U_t^{\hat{a}'},
\quad H_{t}^{L,\hat{a}}=H_{t}^{L,\hat{a}'}.
\]
If this equality holds for all actions, PACT reduces at the representation level to the action-shared coordination representation. Thus, PACT can recover an action-shared representation by assigning identical embeddings to all actions. When actions rely on different teammate relations, distinct action embeddings allow the same self-attention network to form an action-conditioned coordination representation for each action.

The main value-based instantiation is trained with temporal-difference learning. Let \inlinemath{\bar{\theta}} denote the target-network parameters. For the executed ego action \inlinemath{a_{t,i}}, the target is
\[
y_t
=r_t+\gamma(1-d_t)
\max_{\hat{a}_{t+1,i}\in\mathcal{A}_i}
Q_{\bar{\theta}}^{\hat{a}_{t+1,i}}(\hat{\boldsymbol{s}}_{t+1}),
\]
where \inlinemath{d_t} indicates episode termination. The corresponding value loss is
\[
\mathcal{L}_{Q}
=\left(Q_{\theta}^{a_{t,i}}(\hat{\boldsymbol{s}}_t)-y_t\right)^2.
\]
If the selected team-state inference module uses an auxiliary reconstruction loss, the total objective is
\[
\mathcal{L}=\mathcal{L}_{Q}+\lambda_{\mathrm{rec}}\mathcal{L}_{\mathrm{rec}},
\]
where \inlinemath{\mathcal{L}_{\mathrm{rec}}} is specified by the chosen team-state inference module. When no auxiliary reconstruction loss is used, \inlinemath{\lambda_{\mathrm{rec}}=0}.

\begin{table*}[t]
\centering
\small
\renewcommand{\arraystretch}{1.18}
\setlength{\tabcolsep}{2.0pt}
\begin{tabular}{l@{\hspace{0.4em}}ccc@{\hspace{0.6em}}ccc@{\hspace{0.6em}}ccc}
\toprule
 & \multicolumn{3}{c}{LBF} & \multicolumn{3}{c}{Navigation} & \multicolumn{3}{c}{Wolfpack} \\
\cmidrule(lr){2-4}\cmidrule(lr){5-7}\cmidrule(l){8-10}
Method
& small & medium & large
& small & medium & large
& small & medium & large \\
\midrule
\textbf{AE-PACT}
& \bperfline{1.73}{0.23} & \bperfline{2.57}{0.37} & \bperfline{2.97}{0.43}
& \bperfline{0.13}{0.23} & \bperfline{0.23}{0.34} & \bperfline{0.28}{0.22}
& \bperfline{4.42}{0.28} & \bperfline{23.55}{3.47} & \bperfline{28.16}{3.19}
\\
w/o Action-Cond.
& \perfline{1.17}{0.39} & \perfline{2.34}{0.29} & \perfline{2.89}{0.41}
& \perfline{-0.04}{0.12} & \perfline{-0.05}{0.07} & \perfline{0.17}{0.27}
& \perfline{2.34}{0.59} & \perfline{9.60}{8.00} & \perfline{19.83}{5.47}
\\
w/o Action-Cond. Attn.
& \perfline{1.21}{0.34} & \perfline{2.20}{0.68} & \perfline{2.78}{0.88}
& \perfline{-0.22}{0.04} & \perfline{0.02}{0.00} & \perfline{-0.07}{0.02}
& \perfline{2.38}{0.80} & \perfline{8.35}{4.77} & \perfline{15.32}{7.88} \\
\bottomrule
\end{tabular}
\caption{Average test return of {AE-PACT} and its ablations under the team-type shift setting. Small, Medium, and Large correspond to \(\{1,2,8\}\) for LBF, \(\{1,2,4\}\) for Navigation, and \(\{1,3,5\}\) for Wolfpack. Each result uses the checkpoint with the highest mean training return across 8 seeds and reports its corresponding mean test return with 95\% confidence bounds. Bold indicates the highest mean test return.}
\label{tab:ablation_placeholder}
\end{table*}

\section{Experiments}
The experiments answer four questions. First, does {PACT} outperform the baselines across different observation scopes and open-team settings? Second, which components contribute to its performance gains? Third, does {PACT} form distinguishable action-conditioned coordination representations across actions, and are these representations associated with improved test performance? Fourth, can {PACT} be integrated with methods using different team-state inference modules and learning objectives to improve their performance?

\subsection{Experimental Setup}
\subsubsection{Environments and Openness Setting}

The experiments cover three partially observable grid-world environments. LBF is a cooperative collection task on a \inlinemath{12\times12} grid, where agents retrieve level-assigned objects jointly \citep{albrecht2013hba}. Navigation is based on cooperative coverage \citep{tacchetti2019relational}; in the penalized variant used here, agents jointly cover two destinations on a \inlinemath{12\times12} grid \citep{rahman2023gpl}. Wolfpack is a cooperative pursuit task on a \inlinemath{10\times10} grid, where hunters capture a moving prey by surrounding it \citep{leibo2017social}. Partial observability restricts the entities visible to the learner. The observation scopes are \inlinemath{\{1,2,8\}} in LBF, \inlinemath{\{1,2,4\}} in Navigation, and Manhattan radii \inlinemath{\{1,3,5\}} in Wolfpack. Detailed task and observation definitions are in {Appendix~\ref{app:environment_openness}}.

Environment openness allows teammates to enter and leave during an episode. In LBF and Navigation, teammates alternate sampled active spans of 10--20 timesteps and inactive spans of 15--25 timesteps, with randomized re-entry subject to the active-team-size limit. Wolfpack uses a stochastic scheduler with a minimum alive-time constraint. Two open-team settings are considered. Under the  {team-size shift}, training uses at most three active agents and testing uses at most five. Under the  {team-type shift}, the teammate policy pools differ between training and testing while the team-size setting is fixed. The detailed environment openness and teammate pools are in {Appendix~\ref{app:environment_openness}}.

\subsubsection{Evaluated Methods}

The baselines include {AE-GPL} and {VAE-GPL} as representative PO-GPL methods with deterministic and variational team-state reconstruction, respectively \citep{rahman2023gpl}. {CIAO} provides a cooperative-game-theoretic coordination baseline \citep{wang2024ciao}. Since its original setting assumes global team information, the AE team-state reconstruction module from PO-GPL is attached to its coordination module. This preserves the CIAO coordination design while aligning its input interface with the setting studied here. Finally, {DRQN} and {PPO} provide conventional recurrent value-learning and on-policy policy-optimization references, respectively \citep{hausknecht2015drqn,schulman2017ppo}. {PACT} is instantiated with the AE and VAE team-state reconstruction modules from PO-GPL, denoted as {AE-PACT} and {VAE-PACT}, respectively.
Detailed network architectures and hyperparameters are in {Appendix~\ref{app:hyperparameters}}, with computational costs in {Appendix~\ref{app:efficiency}}.

\subsubsection{Training and Test Setup} 
All methods train for 6.4 million timesteps with 8 seeds under the same environment and open-team settings. We report mean test return across seeds with 95\% confidence bounds at checkpoints saved every 160000 timesteps. Summary comparisons, including the team-type shift results in Table~\ref{tab:team_type_main_placeholder}, select the checkpoint with the highest mean training return rather than using test performance for selection.

\subsection{Main Results}
\begin{figure}[t]
\centering
\includegraphics[width=1\columnwidth]{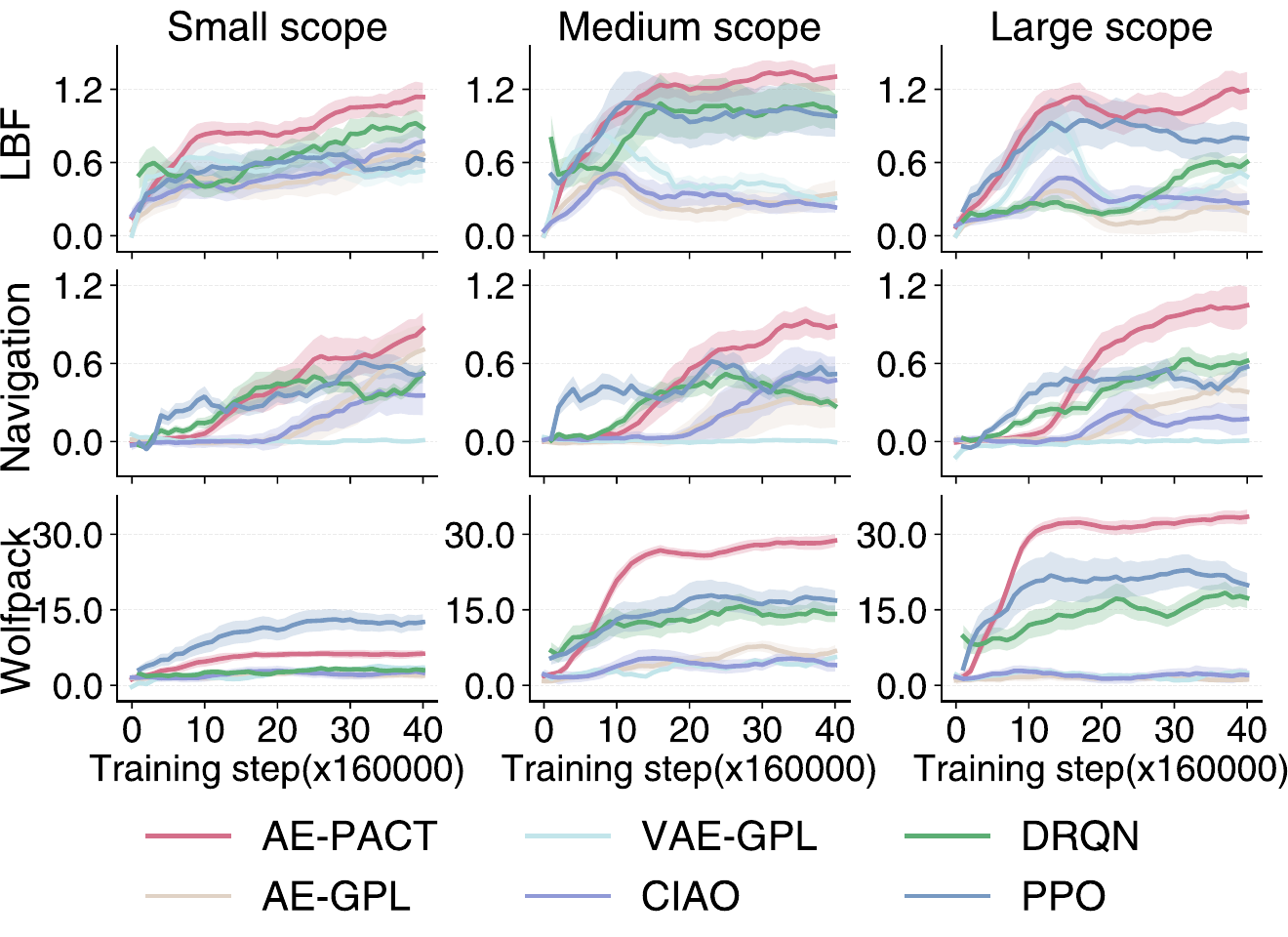}
\caption{Average test return of AE-PACT and baselines under the team-size shift setting across environments and observation scopes. All curves are averaged across 8 seeds.}
\label{fig:team_size_curves_placeholder}
\end{figure}

\subsubsection{Team-size Shift}
Figure~\ref{fig:team_size_curves_placeholder} reports the average test return under the team-size shift setting. {AE-PACT} achieves the highest average test return in eight of the nine environment--scope combinations, while PPO performs better under the small observation scope in Wolfpack. {AE-PACT} also shows generally steadier late-training test return. Several baselines exhibit larger fluctuations or late-stage degradation.

\subsubsection{Team-type Shift}
Table~\ref{tab:team_type_main_placeholder} reports the average test return under the team-type shift setting. {AE-PACT} achieves the highest reported mean test return in eight of the nine settings. PPO obtains the highest mean test return under the small observation scope in Wolfpack.

\begin{figure}[t]
\centering
\includegraphics[width=1\columnwidth]{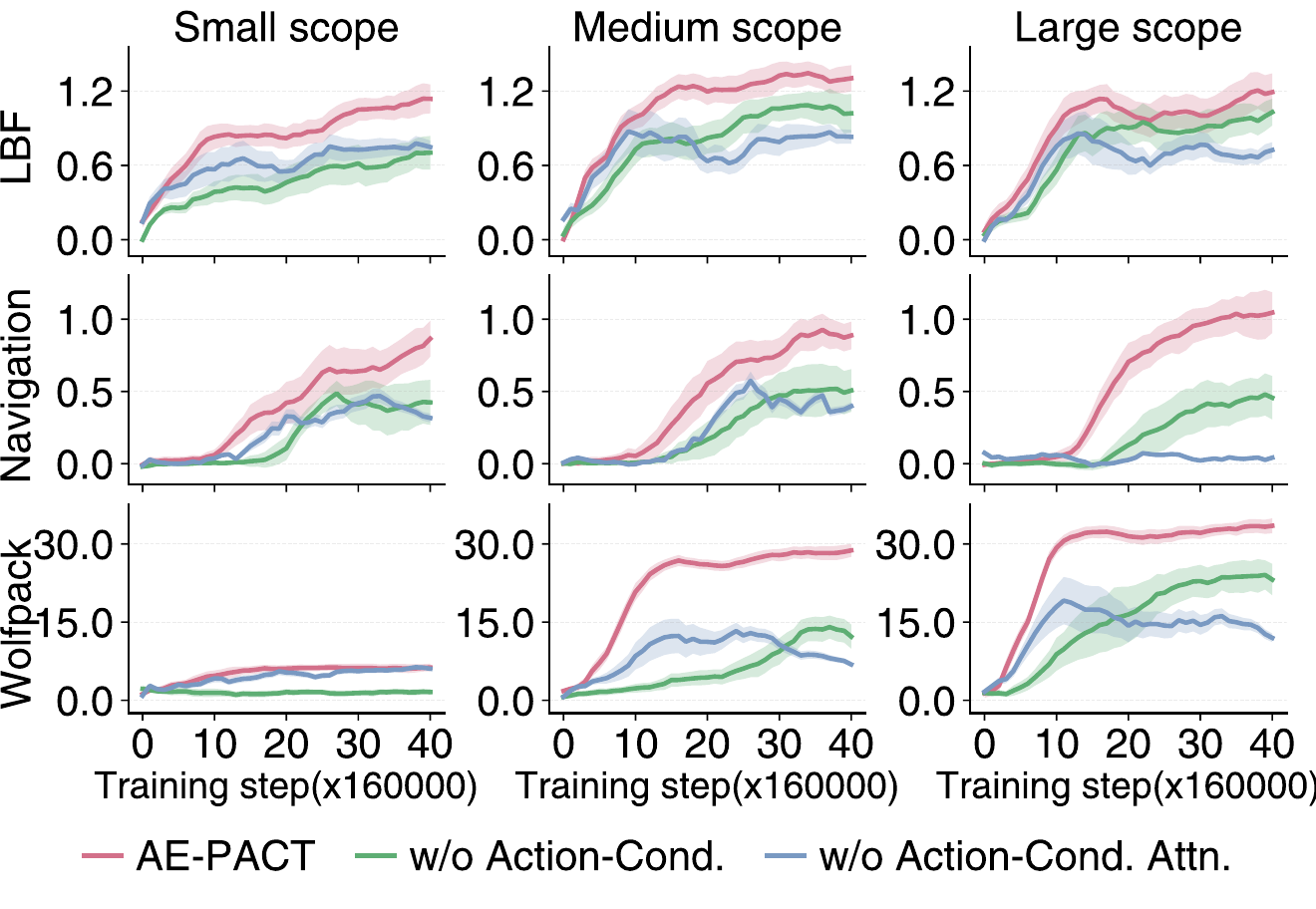}
\caption{Average test return of {AE-PACT} and its ablations under the team-size shift setting across environments and observation scopes. All curves are averaged across 8 seeds.}
\label{fig:albation_team_size_result}
\end{figure}

\begin{table*}[t]
\centering
\small
\renewcommand{\arraystretch}{1.20}
\setlength{\tabcolsep}{0pt}

\begin{tabular*}{\textwidth}{@{\extracolsep{\fill}}l*{9}{l}@{}}
\toprule
 & \multicolumn{3}{c}{LBF} & \multicolumn{3}{c}{Navigation} & \multicolumn{3}{c}{Wolfpack} \\
\cmidrule(lr){2-4}\cmidrule(lr){5-7}\cmidrule(l){8-10}
PACT integration
& \multicolumn{1}{c}{small} & \multicolumn{1}{c}{medium} & \multicolumn{1}{c}{large}
& \multicolumn{1}{c}{small} & \multicolumn{1}{c}{medium} & \multicolumn{1}{c}{large}
& \multicolumn{1}{c}{small} & \multicolumn{1}{c}{medium} & \multicolumn{1}{c}{large} \\
\midrule
VAE-GPL $\rightarrow$ VAE-PACT
& \deltaperf{$+0.33$}{$59\%$} & \deltaperf{$+0.60$}{$91\%$} & \deltaperf{$+1.12$}{$180\%$}
& $-0.06$ & $+0.07$ & $-0.03$
& \deltaperf{$-0.83$}{$27\%$} & \deltaperf{$+13.56$}{$221\%$} & \deltaperf{$+25.42$}{$738\%$} \\
PPO $\rightarrow$ PACT-PPO
& \deltaperf{$+0.27$}{$54\%$} & \deltaperf{$+0.35$}{$27\%$} & \deltaperf{$+0.79$}{$84\%$}
& $+0.05$ & $+0.16$ & $-0.53$
& \deltaperf{$-1.75$}{$13\%$} & \deltaperf{$+2.59$}{$17\%$} & \deltaperf{$+6.46$}{$31\%$} \\
DRQN $\rightarrow$ PACT-DRQN
& \deltaperf{$-0.10$}{$8\%$} & \deltaperf{$-0.02$}{$2\%$} & \deltaperf{$+1.15$}{$262\%$}
& $-0.51$ & $-0.40$ & $-0.51$
& \deltaperf{$-0.03$}{$1\%$} & \deltaperf{$+9.53$}{$55\%$} & \deltaperf{$+19.40$}{$96\%$} \\
CIAO $\rightarrow$ PACT-CIAO
& \deltaperf{$-0.19$}{$22\%$} & \deltaperf{$+0.15$}{$23\%$} & \deltaperf{$+0.77$}{$123\%$}
& $-0.30$ & $-0.32$ & $-0.16$
& \deltaperf{$+4.66$}{$164\%$} & \deltaperf{$+18.54$}{$469\%$} & \deltaperf{$+26.31$}{$684\%$} \\
\bottomrule
\end{tabular*}
\caption{Cross-method generality under the team-size shift setting, team-type shift results are in {Appendix~\ref{app:cross_method_type}}. Each cell reports the change in test return after integrating PACT into the corresponding baseline, with the absolute change followed by the percentage change in parentheses. Percentages are omitted for Navigation because its test return fluctuate substantially, which can make relative changes misleading. Each comparison uses the checkpoint with the highest mean training return across 8 seeds and its corresponding mean test return. }
\label{tab:cross_method_generality}
\end{table*}

\subsection{Ablation Study}
The ablation study examines the two main design choices of {AE-PACT}. {w/o Action-Cond.} removes pre-action injection. It retains the attention module and forms one action-shared coordination representation. {w/o Action-Cond. Attn.} further removes the attention-based coordination module. Both variants use the same inferred team-state information and training setting as {AE-PACT}.

Figure~\ref{fig:albation_team_size_result} reports the average test return under the team-size shift setting. During early training, {w/o Action-Cond. Attn.} often performs better than {w/o Action-Cond.}. This order usually reverses later in training. This pattern suggests that the simpler value head is easier to optimize early, while the retained attention module supports stronger late-stage test performance. {AE-PACT} consistently outperforms both variants.

Table~\ref{tab:ablation_placeholder} reports the team-type shift results. {AE-PACT} achieves the highest average test return in all nine settings. Removing pre-action conditioning reduces performance in every setting. Removing the full action-conditioned attention design causes a further reduction in most settings. The differences are especially clear in Navigation and Wolfpack. These results show that both components contribute to the final performance.

\subsection{Action-Conditioned Coordination Representation Analysis}
The analysis contains two complementary tests. First, it examines whether {AE-PACT} produces distinguishable action-conditioned coordination representations. For each observation scope, 512 states are sampled from multiple test episodes. For every sampled state, the final {AE-PACT} representation is extracted for each ego action. Pairwise cosine distance is used to measure the difference between these representations, with a larger distance indicating greater representational distinction. The distances are then averaged across the sampled states \citep{salton1975vector}. Second, the analysis examines whether these distinguishable representations are associated with stronger test performance. It compares three representative coordination models: {AE-PACT}, AE-GPL, and {w/o Action-Cond.}. They use the same AE-based team-state inference setting and the same 64 initial environment seeds for each observation scope. For each method and initial state, one rollout is generated for every candidate ego action. The ego agent is forced to execute the corresponding action at \inlinemath{t=0} and follows its greedy policy thereafter until episode termination. The maximum, minimum, and mean test return are computed across these rollouts and averaged over all initial states.

\begin{figure}[t]
\centering
\includegraphics[width=1\columnwidth]{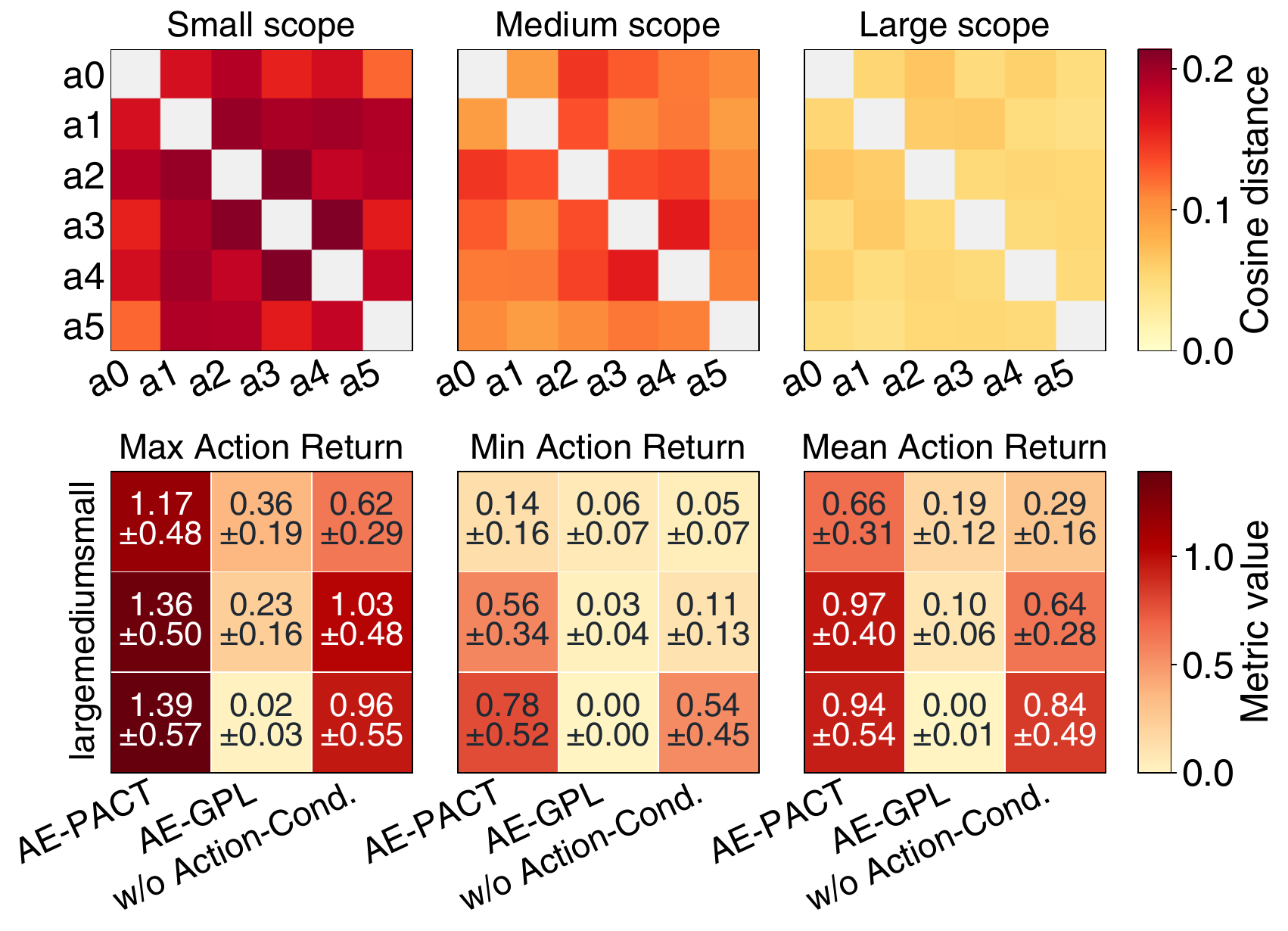}
\caption{Action-conditioned coordination representation and first-action test return analysis in LBF under the team-size shift setting; results for the other environments are in {Appendix~\ref{app:representation_analysis}}. Top: Pairwise cosine distances between {AE-PACT} representations for different actions, averaged over 512 rollout states; larger values indicate more distinct representations. Bottom: Maximum, minimum, and mean test return after forcing each candidate first action, averaged over 64 shared initial environment seeds, with 95\% confidence bounds.}
\label{fig:diagnostic_placeholder}
\end{figure}

The top row of Figure~\ref{fig:diagnostic_placeholder} shows nonzero off-diagonal distances under all observation scopes, indicating that different actions induce distinguishable representations from the same state. In the bottom row, AE-PACT achieves the highest maximum, minimum, and mean first-action test return at all three scopes. Together, these results show that distinguishable action-conditioned representations are accompanied by stronger observed outcomes across candidate first actions, without establishing a causal relationship.

\subsection{Cross-Method Generality}
To evaluate whether PACT generalizes beyond AE-PACT, we integrate it into VAE-GPL, PPO, DRQN, and CIAO, covering different team-state inference modules, optimization objectives, and coordination designs. Table~\ref{tab:cross_method_generality} shows that PACT improves a majority of settings for three of the four baselines, with the most consistent gains in LBF and Wolfpack. Results in Navigation are less consistent, particularly for the DRQN and CIAO integrations, possibly due to its sparse, penalty-sensitive returns and higher test-return variability. Thus, the gains depend on the environment and the coordination method.

\section{Conclusion}
This paper identifies a counterintuitive phenomenon between team-state inference and coordination performance, highlighting information organization as an important factor in action evaluation. {PACT} mitigates this bottleneck by injecting each action before attention aggregation, allowing it to guide the organization of inferred team information. Experiments across three environments, two open-team settings, and multiple observation scopes show improved coordination in most settings, while ablations and representation analyses support the design.

\paragraph{Limitations.} PACT enumerates discrete actions and has not been evaluated in continuous-control or embodied domains. Its representational advantage is supported empirically rather than theoretically, and the evaluation is limited to three grid-based benchmarks. Extending PACT to continuous control and broader domains remains future work.
\section*{Acknowledgments}
This work was supported by the National Numerical Wind Tunnel, the Fundamental and Interdisciplinary Disciplines Breakthrough Plan of the Ministry of Education of China (No.~JYB2025XDXM202), and the Stable Support Project of China Ship Scientific Research Center (No.~WDZC70202020105).

\bibliography{references}

\onecolumn
\raggedbottom
\appendix
\setcounter{secnumdepth}{2}
\newcommand{\deltaperfstack}[2]{\begin{tabular}[t]{@{}c@{}}#1\\#2\end{tabular}}
\section*{Appendices}
\numberwithin{figure}{section}
\numberwithin{table}{section}

This supplementary material provides evidence and implementation details omitted from the main paper. Appendix~\ref{app:diagnostic} reports the team-type counterpart of the diagnostic analysis. Appendix~\ref{app:environment_openness} specifies the environments, openness mechanisms, and teammate pools. Appendix~\ref{app:efficiency} evaluates computational efficiency and action-space scaling. Appendix~\ref{app:hyperparameters} documents architectures and hyperparameters. Appendix~\ref{app:representation_analysis} extends the representation and first-action return analysis, and Appendix~\ref{app:cross_method_type} reports cross-method generality under the team-type shift.

\section{Additional Counterintuitive Phenomenon Diagnostic Results}
\label{app:diagnostic}

This section reports the team-type shift counterparts to Figures~\ref{fig:motivation_recon} and~\ref{fig:motivation_perf_placeholder} in the main paper. The environments, observation scopes, and plotting conventions remain unchanged. The test protocol uses the teammate pools described in Appendix~\ref{app:environment_openness}.

All results use 8 seeds, consistent with the main paper. Shaded regions report 95\% confidence bounds across seeds.

\begin{figure}[htbp]
\centering
\includegraphics[width=\textwidth]{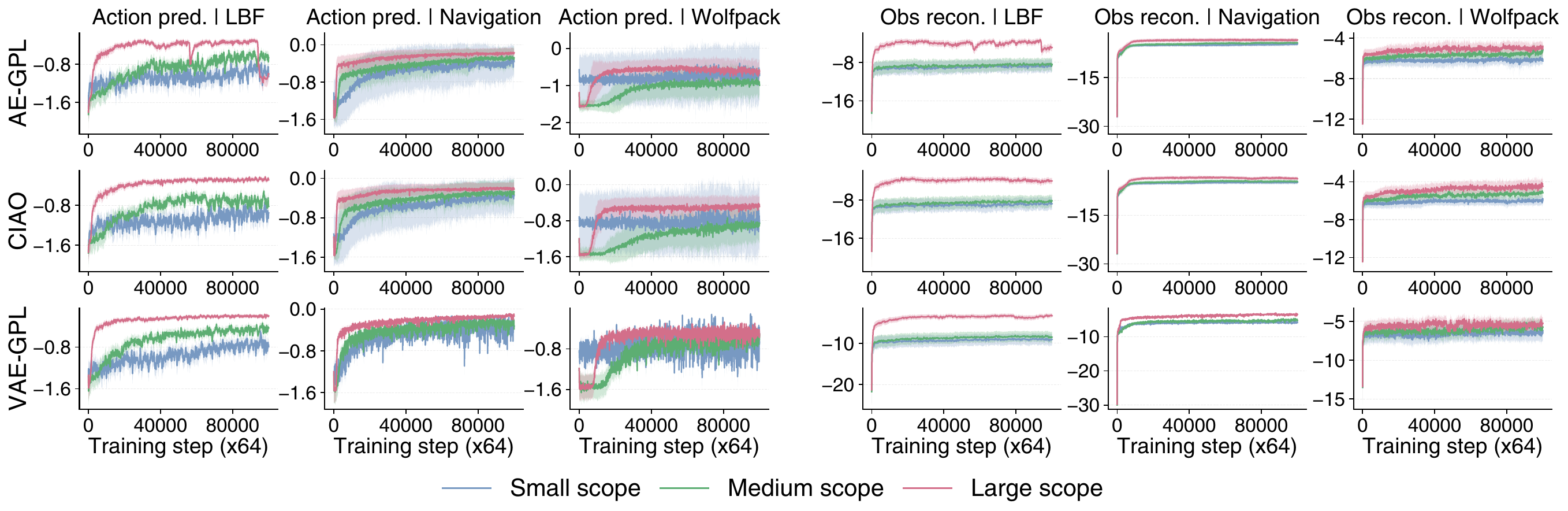}
\caption{Team-state inference under the team-type shift setting. Left: action-prediction log probability. Right: observation-reconstruction log probability. Higher values indicate better predictive or reconstruction fit. Curves are averaged across 8 seeds.}
\label{fig:app_type_shift_recon}
\end{figure}

\begin{figure}[htbp]
\centering
\includegraphics[width=0.72\textwidth]{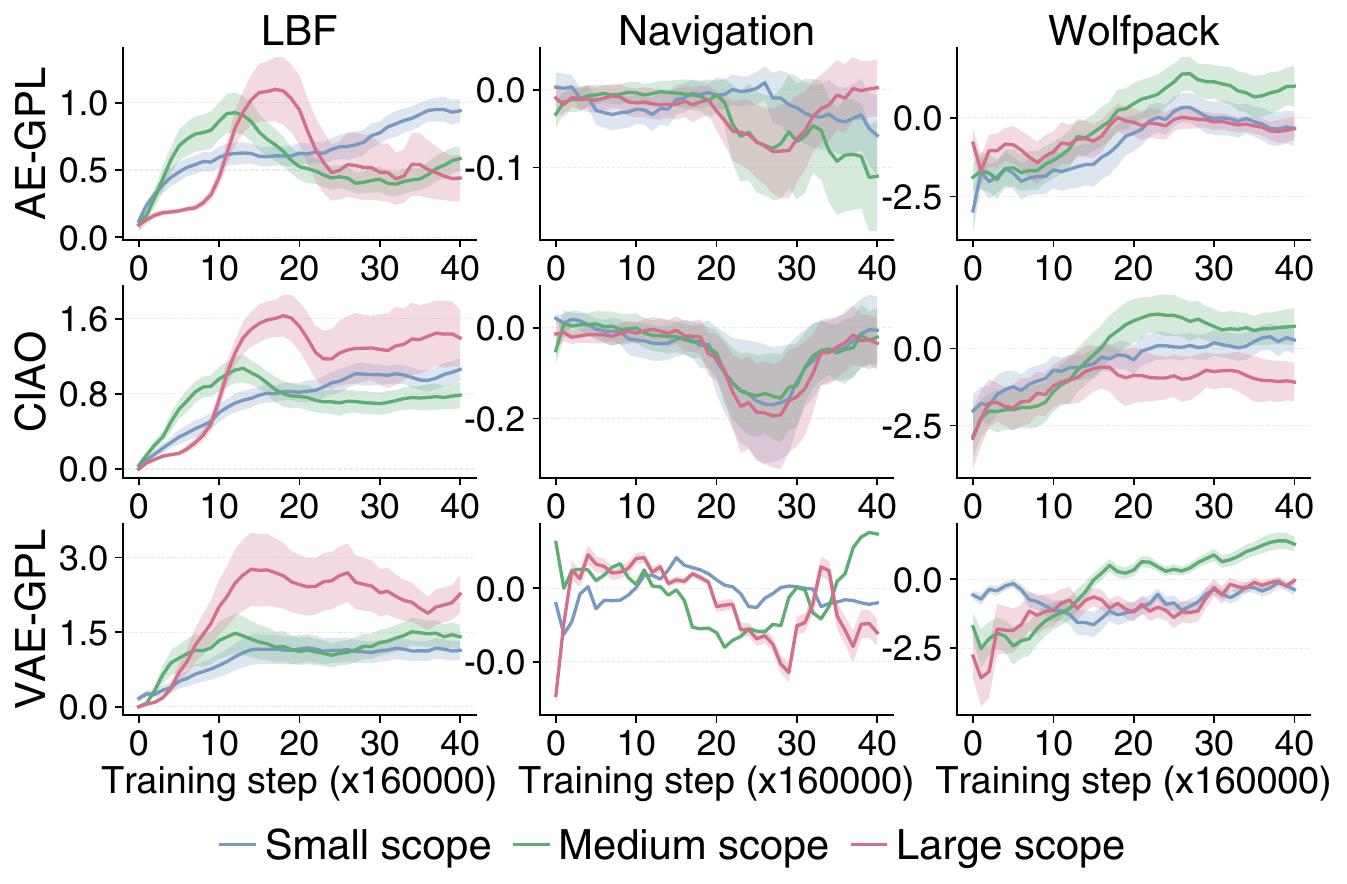}
\caption{Average test return under the team-type shift setting. Higher values indicate better coordination performance. Curves are averaged across 8 seeds.}
\label{fig:app_type_shift_reward}
\end{figure}

The team-type shift results reproduce the phenomenon observed under the team-size shift. Broader observation scopes often improve action prediction and observation reconstruction, especially in LBF and Navigation, but the corresponding test return is not consistently higher across methods and environments. These results indicate that improved team-state inference does not by itself guarantee better coordination under shifted teammate types.

\FloatBarrier

\section{Environment and Openness Details}
\label{app:environment_openness}

\subsection{Environments and Observation Scopes}

The experiments use three open ad hoc teamwork benchmarks. Together, they cover cooperative collection, pursuit, and spatial coordination under partial observability.

\textit{Level-Based Foraging (LBF).} In LBF, agents cooperate to retrieve food items distributed over a \(12 \times 12\) grid world. Each agent and each food item is assigned a level. Agents can move in the four cardinal directions and attempt to load a food item in a neighboring cell. A food item is collected only when the sum of the levels of the neighboring agents that choose the loading action is at least as large as the food level. The learner receives reward when it participates in a successful collection. Partial observability is induced by restricting the learner to a local observation window centered on its current position.

\textit{Wolfpack.} In Wolfpack, the learner must cooperate with teammates to capture a moving prey in a \(10 \times 10\) grid world. Hunters and prey can move in the four cardinal directions. A capture occurs when at least two hunters occupy cells adjacent to the prey. The learner receives positive reward when it participates in a successful capture and receives a penalty when it approaches the prey without sufficient teammate support. Partial observability is induced by restricting the learner to agents and prey within a bounded Manhattan distance from its current position.

\textit{Penalized Cooperative Navigation.} In Navigation, multiple agents move in a \(12 \times 12\) grid world and must simultaneously cover a pair of destination cells. A positive reward is given when the two destinations are covered together, while the learner receives a penalty if it reaches one destination without a teammate covering the other. After a successful coverage event, a new pair of destination cells is sampled. The task is designed so that the two destinations are often far apart, which makes coordination under partial observability necessary. As in LBF, the learner only observes teammates and destination cells within a local observation window centered on its current position.

Partial observability is imposed by restricting the entities visible to the learner. The observation scopes are $\{1,2,8\}$ for LBF, $\{1,2,4\}$ for Navigation, and Manhattan radii $\{1,3,5\}$ for Wolfpack. The task dynamics and open-team protocol are fixed within each observation condition.

\begin{table}[!htbp]
\centering
\small
\renewcommand{\arraystretch}{1.15}
\setlength{\tabcolsep}{3pt}
\begin{tabular}{@{}>{\raggedright\arraybackslash}p{0.20\columnwidth} >{\centering\arraybackslash}p{0.14\columnwidth} >{\centering\arraybackslash}p{0.22\columnwidth} >{\raggedright\arraybackslash}p{0.22\columnwidth}@{}}
\toprule
Environment & Grid & \shortstack{Observation\\scopes} & Task type \\
\midrule
LBF & $12\times12$ & $\{1,2,8\}$ & Cooperative collection \\
Navigation & $12\times12$ & $\{1,2,4\}$ & Cooperative coverage \\
Wolfpack & $10\times10$ & $\{1,3,5\}$ & Cooperative pursuit \\
\bottomrule
\end{tabular}
\caption{Environment and observation settings used in the experiments.}
\label{tab:app_environment_settings}
\end{table}

\subsection{Environment Openness}

Teammates can enter and leave during an episode, so the active team composition changes over time. In LBF and Navigation, a teammate remains active for a sampled 10--20 timesteps, becomes inactive for 15--25 timesteps, and can then re-enter through a randomized queue when the active-team-size limit permits. Wolfpack uses a stochastic open scheduler with a minimum alive-time constraint rather than the same fixed lifetime and waiting-time rule. The exact environment-specific task and scheduler details are summarized here for reproducibility.

Two train--test settings are evaluated. Under the team-size shift, training uses at most three active agents and testing uses at most five active agents. Under the team-type shift, the teammate policy pools differ between training and testing while the team-size protocol is held fixed. The teammate policy pools used under the different settings are listed in Appendix~\ref{app:teammate_pools}.

\subsection{Teammate Policy Pools}
\label{app:teammate_pools}

LBF and Navigation use two policy families. The \texttt{H*} policies are hand-designed heuristics with different target-selection and coordination rules. The \texttt{A2C*} policies are independently trained instances of the same A2C actor--critic family; their indices identify different trained policies. Wolfpack uses random, greedy, probabilistic, teammate-aware, planning, and learned predator policies, together with waiting variants that modify the corresponding predator behavior. The train and test pools for each environment are listed below.

\paragraph{LBF.}
The LBF team-type split uses the following policy identifiers:

\begin{description}
\item[Training pool:] \texttt{H7, H6, A2C0, A2C2, A2C4, A2C6, H1, H3, H4}.
\item[Test pool:] \texttt{H8, H5, A2C1, A2C3, A2C5, A2C7, A2C8, A2C9, H2}.
\end{description}

\paragraph{Navigation.}
Navigation uses the following training and test pools; the test pool includes the training policies and additional A2C policies:

\begin{description}
\item[Training pool:] \texttt{H1, H2, H3, H4, A2C0, A2C5}.
\item[Test pool:] \texttt{H1, H2, H3, H4, A2C0, A2C5, A2C1, A2C2, A2C3, A2C4, A2C6, A2C7, A2C8, A2C9}.
\end{description}

\paragraph{Wolfpack.}
Wolfpack uses the following training and test pools; the test pool additionally includes a random policy and waiting variants:

\begin{description}
\item[Training pool:] \texttt{GreedyPredatorAgent, GreedyProbabilisticAgent, TeammateAwarePredator, DistilledCoopAStarAgent, GraphDQNAgent}.
\item[Test pool:] \texttt{RandomAgent, GreedyPredatorAgent, GreedyProbabilisticAgent, TeammateAwarePredator, DistilledCoopAStarAgent, GraphDQNAgent, GreedyWaitingAgent, GreedyProbabilisticWaitingAgent, TeammateAwareWaitingAgent}.
\end{description}

\section{Computational Efficiency and Action-Space Scaling}
\label{app:efficiency}

AE-PACT evaluates all action-conditioned token sets in one vectorized batch using the same action-encoding module, attention network, and value-network parameters. For a fixed configured action space, the parameter count is fixed. Across the scaling benchmark, only the small action-encoding term changes with the configured action count; the attention and value backbones are reused, and no separate full coordination network is instantiated for an individual action. This produces the modest parameter change reported in Table~\ref{tab:app_efficiency_task}, while candidate-conditioned activations and computation scale with the enumerated actions.

We measure the coordination-model forward pass on an NVIDIA A100-SXM4-40GB. Environment interaction, training, and data transfer are excluded. Inputs follow the main experiments: five agent slots, double precision, and batch sizes 1 and 16. Latency is the synchronized wall-clock time of one measured forward pass for one input batch. We discard 30 warm-up calls and report the mean over 600 calls, synchronizing the GPU before and after each timed call. Peak memory is the additional GPU memory allocated by one forward pass: after resetting the peak counter, we subtract the allocation immediately before the pass from the maximum allocation reached during it and report the difference in MiB. This is peak additional allocation, rather than total reserved GPU memory. The parameter count is the number of trainable parameters in the measured model. Random inputs preserve the tensor shapes and execution paths that determine inference cost.

The efficiency analysis compares AE-PACT, AE-GPL, and the two controlled ablations, w/o Action-Cond. and w/o Action-Cond. Attn., under the common inferred team-state interface. PPO and DRQN remain in the main performance and cross-method generality experiments, but are not used as parameter-efficiency references because their original pipelines use different input interfaces and learning objectives.

\begin{table}[htbp]
\centering
\small
\begin{tabular}{@{}lcccc@{}}
\toprule
Method & Configured actions & Parameters & Latency (ms) & Peak memory (MiB) \\
\midrule
AE-PACT & 8 & 0.352M & 3.46 & 6.40 \\
AE-PACT & 64 & 0.359M & 3.49 & 48.94 \\
AE-GPL & 8 & 0.084M & 3.58 & 0.71 \\
AE-GPL & 64 & 0.112M & 3.70 & 30.67 \\
w/o Action-Cond. & 8 & 0.386M & 3.47 & 1.15 \\
w/o Action-Cond. & 64 & 0.393M & 3.42 & 5.62 \\
w/o Action-Cond. Attn. & 8 & 0.153M & 2.45 & 1.05 \\
w/o Action-Cond. Attn. & 64 & 0.161M & 2.42 & 5.52 \\
\bottomrule
\end{tabular}

\caption{Coordination-model inference efficiency at batch size 16 for configured action counts 8 and 64 in the synthetic scaling benchmark. Peak memory denotes the additional GPU allocation during one forward pass.}
\label{tab:app_efficiency_task}
\end{table}

The environment action spaces remain fixed at five actions for Navigation and Wolfpack and six for LBF. Table~\ref{tab:app_efficiency_task} instead uses synthetic coordination inputs with 8 and 64 configured actions. For a configured action count $K$, the benchmark keeps the same graph, node features, edge features, inferred feature size, network widths, and batch size. It generates a length-$K$ action-probability vector for each node from synthetic logits, and the coordination model evaluates the resulting $K$ candidates in one vectorized forward pass. Thus, the sweep changes only the candidate-action dimension; it does not alter task dynamics, execute additional environment actions, or retrain a policy. At batch size 16, AE-PACT has lower measured coordination latency than the AE-GPL pairwise-utility implementation, while using more peak memory. The two ablations provide component-level reference points under the same protocol.

\begin{figure}[htbp]
\centering
\includegraphics[width=0.78\textwidth]{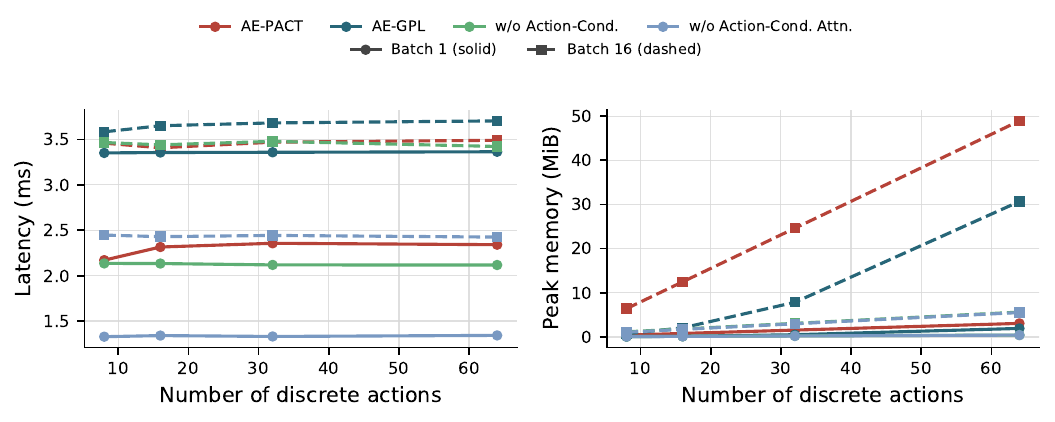}
\caption{Coordination-model scaling over configured action counts 8, 16, 32, and 64 in the synthetic benchmark. Left: synchronized wall-clock latency. Right: peak additional GPU memory. Colors identify methods. Solid lines with circle markers denote batch size 1, and dashed lines with square markers denote batch size 16; this convention is used in both panels.}
\label{fig:app_action_scaling}
\end{figure}

Figure~\ref{fig:app_action_scaling} extends the configured action count from 8 to 64. AE-PACT processes the action dimension as part of one vectorized batch. Its measured latency remains within 2.17--2.36 ms at batch size 1 and 3.41--3.49 ms at batch size 16 on the tested A100. This latency plateau does not imply constant computational complexity. The number of action-conditioned token sets, and hence the operation count, still grows linearly with the configured action count. The tested workloads remain sufficiently small for the GPU to execute the additional operations in parallel, while fixed kernel-launch and synchronization costs remain substantial.

The memory results expose this scaling more directly. AE-PACT peak memory increases from 0.21 to 3.06 MiB at batch size 1 and from 3.36 to 48.94 MiB at batch size 16. Both trends are approximately linear in the number of actions. The batch-1 curve appears nearly flat because the batch-1 and batch-16 curves use the same vertical axis range. AE-GPL grows faster because its pairwise-utility computation materializes a $K\times K$ pairwise utility tensor for every graph edge. The low-rank factorization reduces the inner multiplication dimension but does not remove this tensor, so its dominant pairwise activation memory is approximately $O(K^2)$ and its pairwise multiplication cost is approximately $O(K^2r)$ for rank $r$.

\FloatBarrier

\section{Algorithm Architectures and Hyperparameters}
\label{app:hyperparameters}

This section reports the architectures and hyperparameters used in the main experiments. Every configuration uses 6.4 million environment timesteps, 8 seeds, and 16 parallel environment workers. Checkpoints are saved every 160000 timesteps. Each checkpoint is tested for three episodes per worker with test seed 700. Training and testing follow Appendix~\ref{app:environment_openness}; only the designated team-size or team-type shift differs.

\subsection{Compared Methods and Integration Controls}

The comparisons include inference-based coordination methods, namely AE-GPL, VAE-GPL, and CIAO, as well as PPO and DRQN. The former use an inferred team-state interface, whereas PPO and DRQN provide policy-optimization and recurrent value-learning baselines. PACT is integrated with these baselines to obtain AE-PACT, VAE-PACT, PACT-CIAO, PACT-PPO, and PACT-DRQN.

Whenever a team-state inference module is required, the primary comparisons use the same AE module to control the inferred input. VAE-GPL and VAE-PACT additionally test PACT with the variational module. In all cases, PACT changes the downstream coordination model while retaining the corresponding baseline training protocol.

\begin{figure}[t]
\centering
\includegraphics[width=0.84\textwidth]{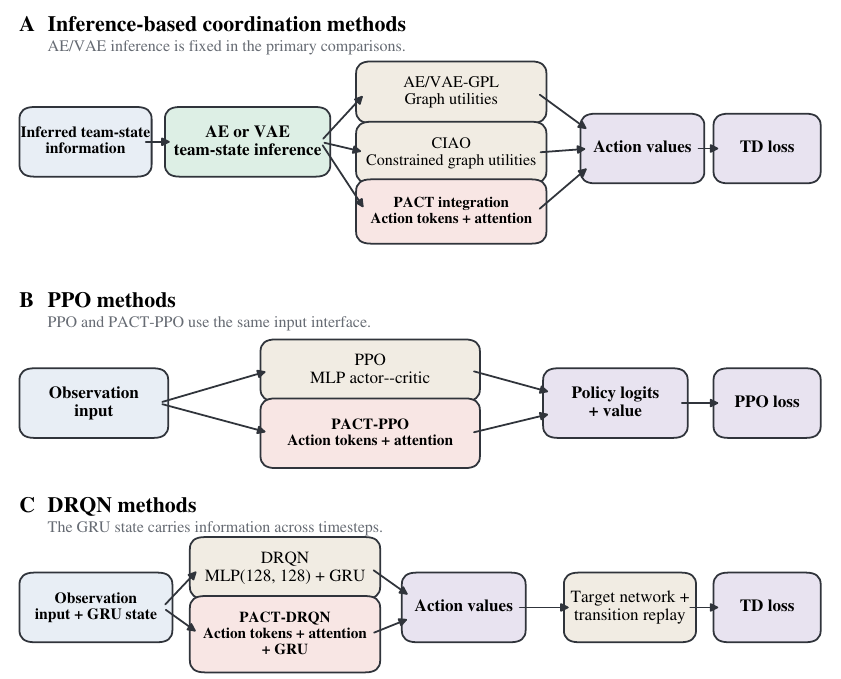}
\caption{Architectures used in the reported comparisons. (A) Inference-based coordination methods use an AE or VAE module before their coordination models. (B) PPO and PACT-PPO use the same policy pipeline, with PACT-PPO adding action-conditioned attention. (C) DRQN and PACT-DRQN use the same recurrent value pipeline, with PACT changing the action-evaluation module.}
\label{fig:app_algorithm_architectures}
\end{figure}

\subsection{Methods with Team-State Inference}

\paragraph{Team-state inference.}
The AE and VAE team-state inference modules follow the PO-GPL implementation. Each potential agent slot is processed by a two-layer observation encoder with widths 100 and 70. A recurrent type-update module maintains a 200-dimensional slot state, comprising 100 state dimensions and 100 teammate-type dimensions. Complete directed graphs without self-edges are used by the state and action inference modules. Their hidden widths are 50, 100, 100, and 50. The state decoder uses widths 70, 100, and 50, and the teammate-action encoder has dimension 16. The VAE variant uses 10 latent particles and adds a KL term with weight 0.1; all other listed dimensions are shared with the AE variant.

\paragraph{GPL and CIAO coordination.}
AE-GPL and VAE-GPL use the original graph-based coordination model. Its individual-utility and pairwise-utility networks each contain two hidden layers of width 70. Pairwise action utilities use a rank-6 factorization. CIAO uses the same AE team-state inference module and a complete coordination graph. Its individual and pairwise utilities are constrained to be nonnegative, and the cooperative-game regularizer has weight 0.5. This input alignment supplies CIAO with inferred slot information rather than global team information.

\paragraph{PACT coordination.}
AE-PACT and VAE-PACT project each ego-conditioned slot feature to width 128. Role embeddings distinguish ego and teammate slots, and a two-layer count-context MLP embeds the active-team statistics. A learned network maps candidate ego actions and inferred teammate-action distributions to width 128. PACT uses \(L=2\) masked self-attention layers, four heads, feed-forward width 256, and dropout 0.1. Each layer includes residual connections and layer normalization. The final ego representation is layer-normalized before a shared \(128\!\rightarrow\!128\!\rightarrow\!1\) value head. Candidate token sets are stacked along the batch dimension and processed together.

During both TD training and test-time candidate evaluation, teammate tokens use inferred teammate-action features. Executed joint actions stored in sampled transitions are used by the learning objective but are not injected into teammate tokens. No future teammate action is provided to action selection.

\begin{table}[!htbp]
\centering
\small
\renewcommand{\arraystretch}{1.16}
\setlength{\tabcolsep}{5pt}
\begin{tabular}{@{}>{\raggedright\arraybackslash}p{0.30\textwidth}>{\raggedright\arraybackslash}p{0.62\textwidth}@{}}
\toprule
Component & Configuration \\
\midrule
AE/VAE slot encoder & MLP widths 100 and 70; recurrent state 200 dimensions (100 state, 100 teammate-type) \\
Inference graph modules & Hidden widths 50, 100, 100, 50; complete directed graph \\
State decoder & Hidden widths 70, 100, 50 \\
VAE sampling & 10 particles; KL weight 0.1 \\
GPL utility head & Individual/pairwise widths 70/70; pairwise rank 6 \\
CIAO head & Complete graph; nonnegative individual/pairwise utilities; regularizer 0.5 \\
PACT token and attention & Width 128; \(L=2\) layers; 4 heads; feed-forward width 256; dropout 0.1 \\
PACT value head & LayerNorm; MLP widths 128 and 1; ego-token output \\
\bottomrule
\end{tabular}
\caption{Network settings for methods with team-state inference.}
\label{tab:app_reconstruction_architecture}
\end{table}

\subsection{PPO and PACT-PPO}

PPO and PACT-PPO do not use a team-state inference module or a recurrent state. Both consume the same environment-provided observation vector. No complete-state field or inferred team-state representation is provided to either method.

PPO applies a two-layer MLP with width 128 to the observation vector. Separate linear actor and critic heads produce the policy logits and state value. PACT-PPO projects the same vector into four width-128 tokens. It adds each candidate-action embedding to the first token and applies $L=2$ shared self-attention layers with four heads, feed-forward width 256, and dropout 0.1. The actor scores the resulting candidate representations. The critic averages all candidate representations and maps the result through a $128\!\rightarrow\!128\!\rightarrow\!1$ MLP.

The PPO update collects 100 steps from each of 16 workers, uses four epochs, and uses minibatches of 256. Generalized advantage estimation sets $\gamma=0.99$ and $\lambda=0.95$. The policy clip is 0.2, the value coefficient is 0.5, the entropy coefficient is 0.01, and the gradient limit is 0.5.

\subsection{DRQN and PACT-DRQN}

Both methods consume the environment observation at each timestep. DRQN applies two 128-unit ReLU layers, a 128-dimensional GRU cell, and a linear action-value head. The GRU state carries information from previous observations. PACT-DRQN uses the same observation and recurrent state, projects the observation into tokens, and inserts candidate-action information before \(L=2\) self-attention layers. The layers use four heads, feed-forward width 256, and dropout 0.1. A shared \(128\!\rightarrow\!128\!\rightarrow\!1\) head predicts the action value, while the GRU updates the recurrent state.

Both methods use transition replay with capacity 200000 and batch size 256. Training uses the smooth-L1 TD loss, discount 0.99, and gradient limit 10. The online network is updated every 64 environment transitions, and the target network is copied every 10000 transitions. Epsilon decreases linearly from 1.0 to 0.05 over the first 70\% of training.

\begin{table}[!htbp]
\centering
\small
\renewcommand{\arraystretch}{1.14}
\setlength{\tabcolsep}{4pt}
\begin{tabular}{@{}>{\raggedright\arraybackslash}p{0.17\textwidth}>{\raggedright\arraybackslash}p{0.24\textwidth}>{\raggedright\arraybackslash}p{0.51\textwidth}@{}}
\toprule
Method & Input & Policy or value architecture \\
\midrule
PPO & Environment observation vector & Two-layer width-128 MLP; separate linear actor and critic \\
PACT-PPO & Same observation vector & Four tokens; width 128; $L=2$; 4 heads; feed-forward width 256; dropout 0.1; candidate-mean critic \\
DRQN & Environment observation and recurrent state & Two-layer width-128 MLP; GRU width 128; linear Q head \\
PACT-DRQN & Same observation and recurrent state & Observation/action tokens; width 128; $L=2$; 4 heads; feed-forward width 256; dropout 0.1 \\
\bottomrule
\end{tabular}
\caption{Architectures for the PPO and recurrent value comparisons.}
\label{tab:app_policy_recurrent_architecture}
\end{table}

\subsection{Ablation Architectures}

The two ablations retain the AE team-state inference module and the same training protocol as AE-PACT. w/o Action-Cond. retains the 128-dimensional two-layer attention network but constructs one team representation before appending the action embedding at the final value head. w/o Action-Cond. Attn. removes action-conditioned attention. It masks and averages active slot tokens, combines this mean with the ego token through a 128-dimensional state encoder, and appends the action embedding only to a marginal value head. Thus, the ablations successively remove pre-attention action conditioning and attention-based interaction aggregation while retaining the upstream inferred information.

\subsection{Training and Loss Settings}

Table~\ref{tab:app_training_hyperparameters} collects the remaining method-specific settings. Reconstruction-based value methods accumulate gradients for four environment steps before each update. Their target networks are softly updated every 100 learner updates with $\tau=0.001$. Epsilon decreases from 1.0 to 0.05 over 70\% of training.

For reconstruction-based models, the total objective combines the TD loss with negative log-likelihood terms for teammate actions, reconstructed state features, and teammate existence. Their weights are 1.0, 0.005, 0.001, and 0.02, respectively. VAE methods additionally use the 0.1 KL weight described above. CIAO adds its regularizer with weight 0.5. Settings not listed in Table~\ref{tab:app_training_hyperparameters} are identical within each controlled method pair.

\begin{table}[!htbp]
\centering
\small
\renewcommand{\arraystretch}{1.16}
\setlength{\tabcolsep}{4pt}
\begin{tabular}{@{}>{\raggedright\arraybackslash}p{0.27\textwidth}>{\raggedright\arraybackslash}p{0.65\textwidth}@{}}
\toprule
Family & Principal training settings \\
\midrule
AE/VAE-GPL, CIAO & $\gamma=0.99$; update period 4; target period 100; $\tau=0.001$; gradient limit 10 \\
AE/VAE-PACT, PACT-CIAO & $\gamma=0.99$; update period 4; target period 100; $\tau=0.001$; gradient limit 10 \\
PPO, PACT-PPO & Rollout 100; 4 epochs; minibatch 256; GAE 0.95; clip 0.2; entropy 0.01; gradient limit 0.5 \\
DRQN, PACT-DRQN & Replay 200000; batch 256; update/target periods 64/10000; discount 0.99; gradient limit 10 \\
\bottomrule
\end{tabular}
\caption{Training settings used by each method group.}
\label{tab:app_training_hyperparameters}
\end{table}

\FloatBarrier

\section{Additional Representation Analysis}
\label{app:representation_analysis}

Figure~\ref{fig:diagnostic_placeholder} reports the action-conditioned coordination representation and first-action return analysis for LBF under the team-size shift. This section extends the same diagnostic to the remaining environments and the team-type shift. The upper heatmaps use 512 test states. For every state and candidate ego action, we extract the final {AE-PACT} coordination representation and average pairwise cosine distances over states. The lower heatmaps force each valid ego action once at \(t=0\), after which the tested method follows its greedy policy until termination. Maximum, minimum, and mean test return are averaged over the initial states, with 95\% confidence bounds reported for each mean.

\FloatBarrier

\begin{figure}[!ht]
\centering
\begin{minipage}[t]{0.485\textwidth}
\centering
\includegraphics[width=\linewidth]{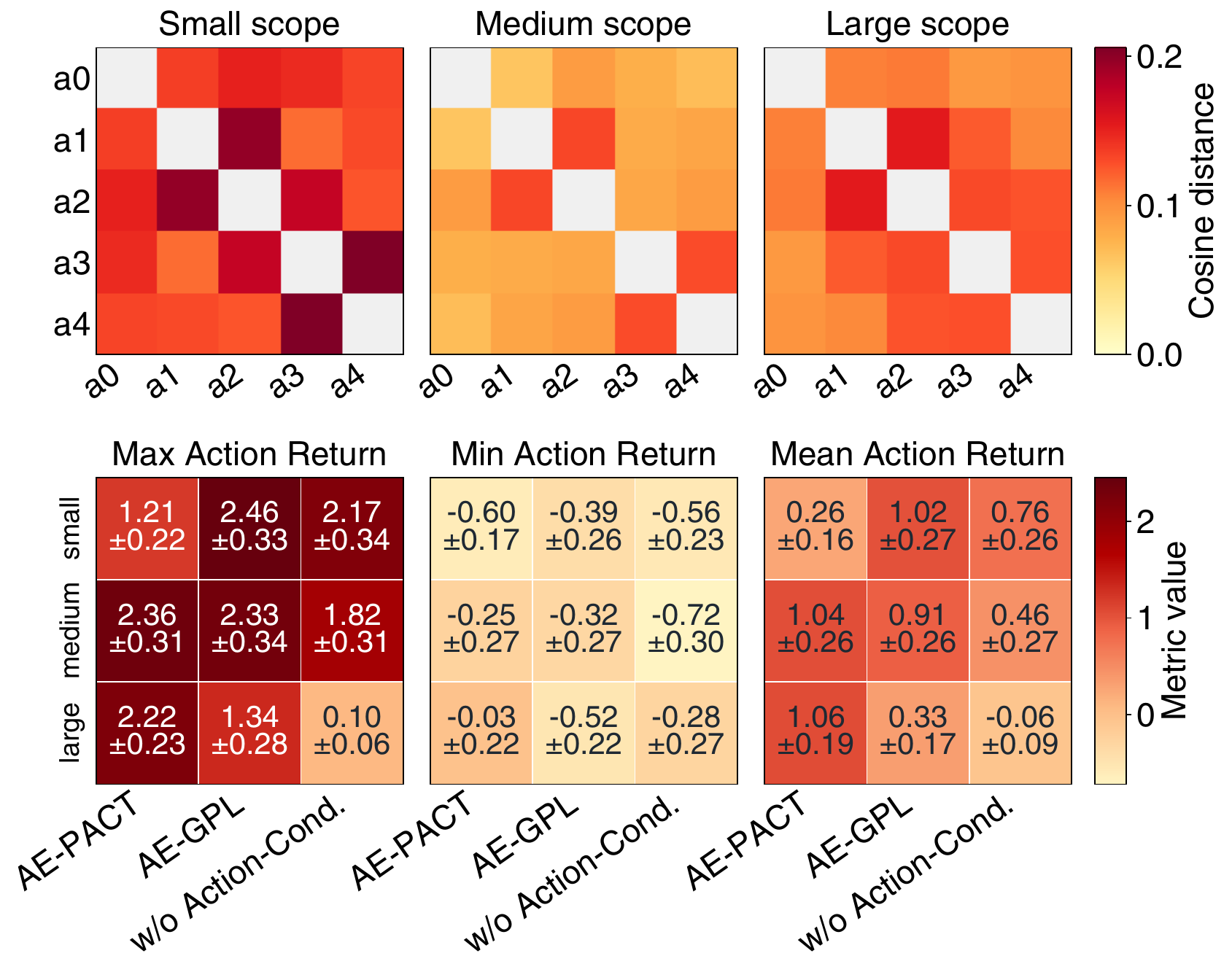}
\captionof{figure}{Navigation representation and first-action test return analysis under the team-size shift. Top: pairwise cosine distances between the {AE-PACT} action-conditioned coordination representations induced by different ego actions, averaged over 512 sampled test states; larger values indicate more distinct representations. Bottom: maximum, minimum, and mean test return after forcing each candidate ego action at \(t=0\) and following the tested model's greedy policy, averaged over the same 64 shared initial environment seeds with 95\% confidence bounds.}
\label{fig:app_navigation_representation_size}
\end{minipage}\hfill
\begin{minipage}[t]{0.485\textwidth}
\centering
\includegraphics[width=\linewidth]{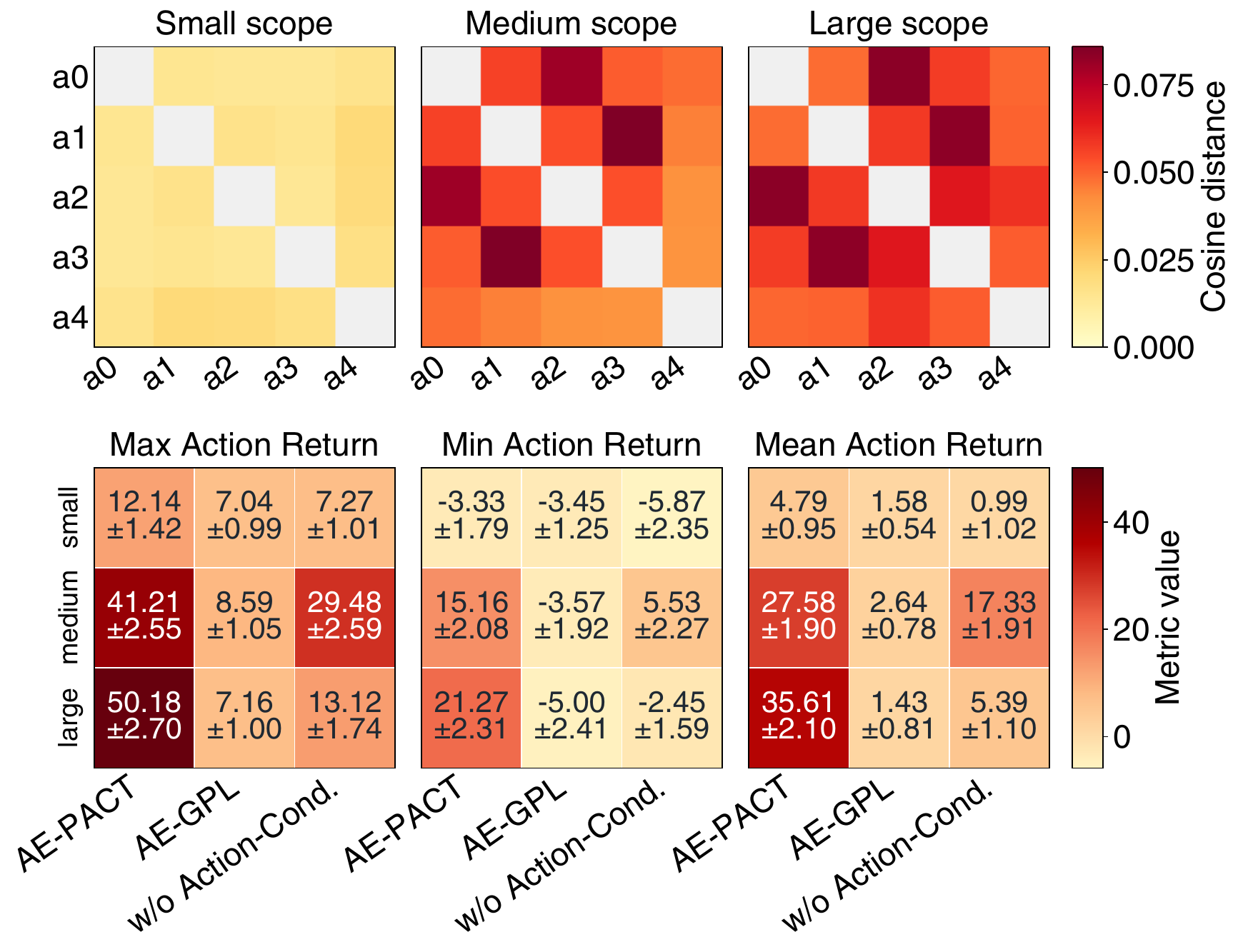}
\captionof{figure}{Wolfpack representation and first-action test return analysis under the team-size shift. Top: pairwise cosine distances between the {AE-PACT} action-conditioned coordination representations induced by different ego actions, averaged over 512 sampled test states; larger values indicate more distinct representations. Bottom: maximum, minimum, and mean test return after forcing each candidate ego action at \(t=0\) and following the tested model's greedy policy, averaged over the same 64 shared initial environment seeds with 95\% confidence bounds.}
\label{fig:app_wolfpack_representation_size}
\end{minipage}
\end{figure}

Figures~\ref{fig:app_navigation_representation_size} and~\ref{fig:app_wolfpack_representation_size} extend the main-paper LBF analysis to the other team-size environments. Both show nonzero off-diagonal representation distances, indicating that action conditioning remains active rather than collapsing to one action-shared representation. The return evidence is environment dependent. In Navigation, AE-GPL has the highest maximum, minimum, and mean return at the small scope. {AE-PACT} has the highest value for all three metrics at the medium and large scopes. In Wolfpack, {AE-PACT} has the highest maximum, minimum, and mean return at all three scopes, with the clearest differences at the medium and large scopes.

\begin{figure}[htbp]
\centering
\begin{minipage}[t]{0.485\textwidth}
\centering
\includegraphics[width=\linewidth]{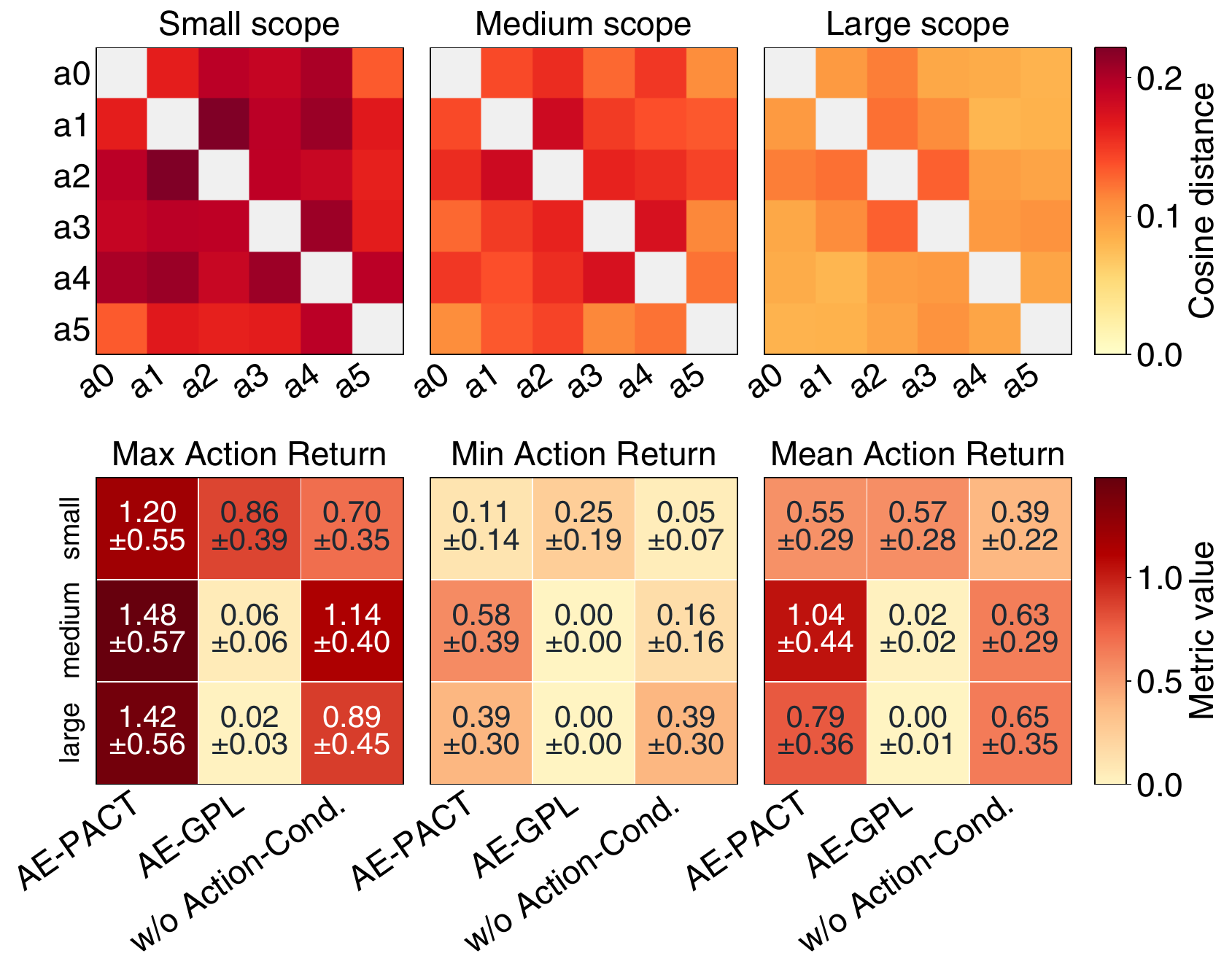}
\captionof{figure}{LBF representation and first-action test return under the team-type shift. Top: pairwise cosine distances between {AE-PACT} action-conditioned coordination representations over 512 sampled test states; larger values indicate greater distinction. Bottom: maximum, minimum, and mean test return after forcing each candidate ego action at \(t=0\) and following the tested model's greedy policy, averaged over 64 shared initial environment seeds with 95\% confidence bounds.}
\label{fig:app_lbf_representation_type}
\end{minipage}\hfill
\begin{minipage}[t]{0.485\textwidth}
\centering
\includegraphics[width=\linewidth]{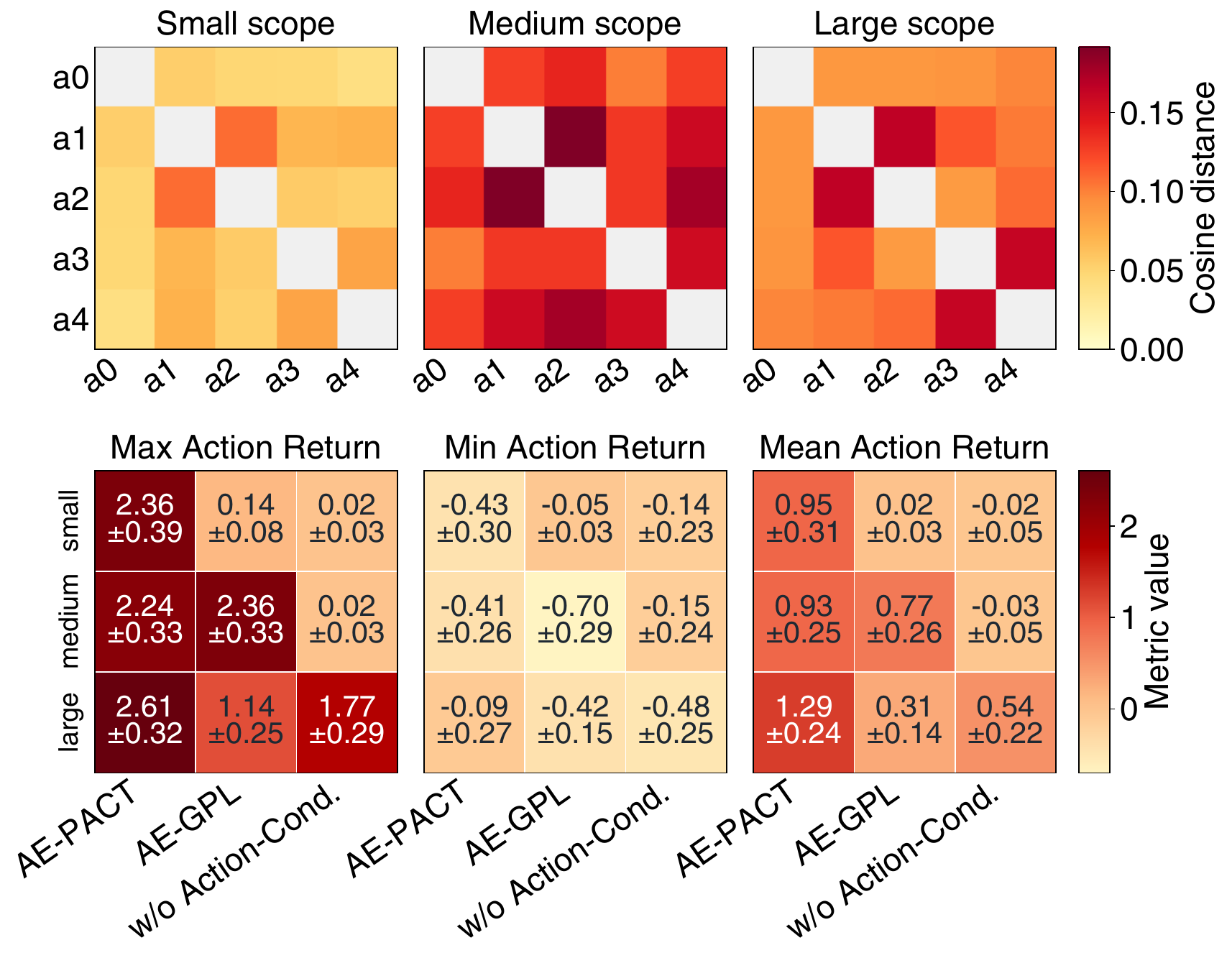}
\captionof{figure}{Navigation representation and first-action test return under the team-type shift. Top: pairwise cosine distances between {AE-PACT} action-conditioned coordination representations over 512 sampled test states; larger values indicate greater distinction. Bottom: maximum, minimum, and mean test return after forcing each candidate ego action at \(t=0\) and following the tested model's greedy policy, averaged over 64 shared initial environment seeds with 95\% confidence bounds.}
\label{fig:app_navigation_representation_type}
\end{minipage}
\end{figure}
\FloatBarrier

\begin{center}
\begin{minipage}[t]{0.65\textwidth}
\centering
\includegraphics[width=0.75\linewidth]{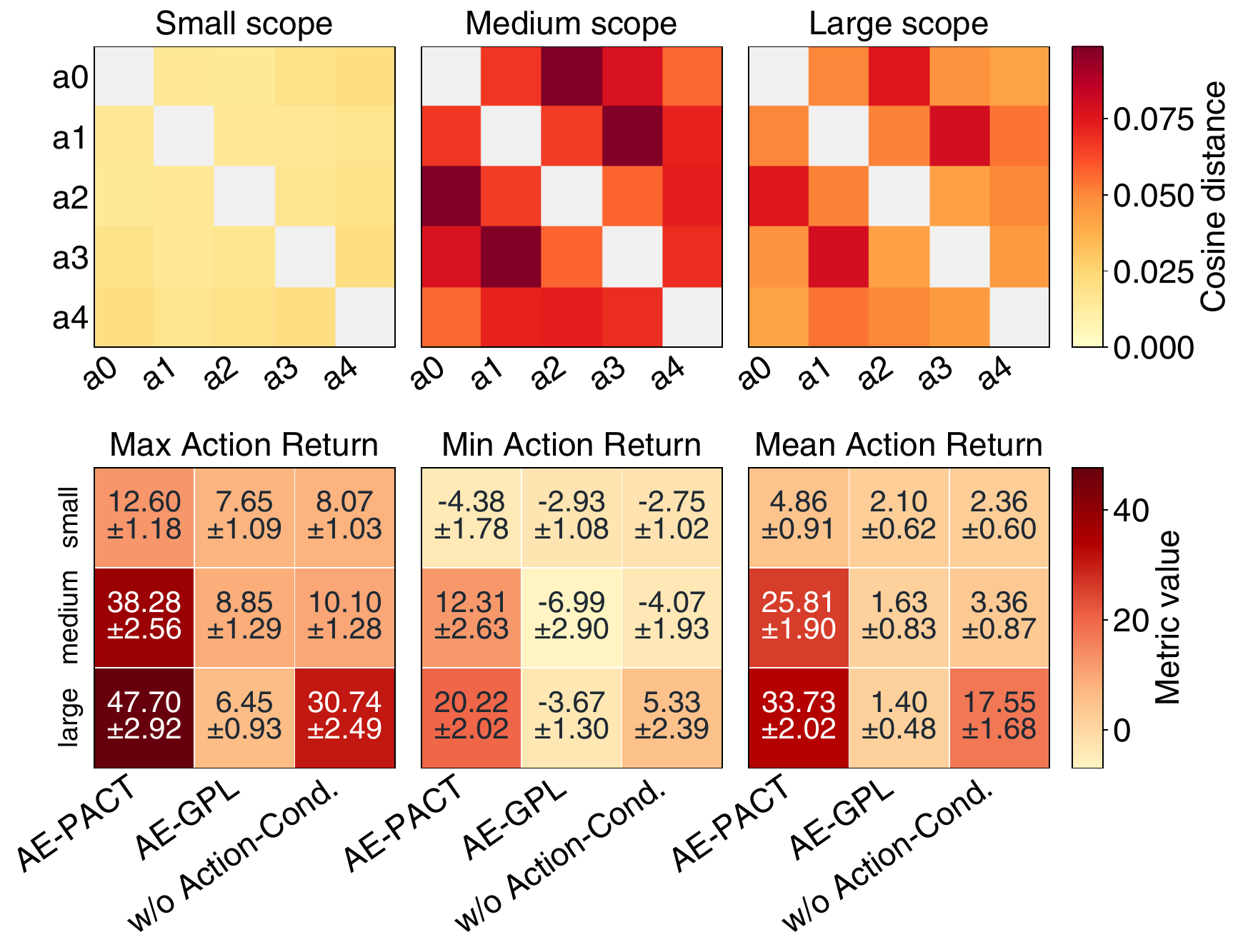}
\captionof{figure}{Wolfpack representation and first-action test return under the team-type shift. Top: pairwise cosine distances between {AE-PACT} action-conditioned coordination representations over 512 sampled test states; larger values indicate greater distinction. Bottom: maximum, minimum, and mean test return after forcing each candidate ego action at \(t=0\) and following the tested model's greedy policy, averaged over 64 shared initial environment seeds with 95\% confidence bounds.}
\label{fig:app_wolfpack_representation_type}
\end{minipage}
\end{center}
\FloatBarrier

Figures~\ref{fig:app_lbf_representation_type}--\ref{fig:app_wolfpack_representation_type} apply the same diagnostic to the team-type shift. The shifted teammate pool increases stochastic variation across the shared initial environments. {AE-PACT} leads most metrics and scopes, with isolated exceptions in LBF at the small scope, Navigation at the medium scope and the small-scope minimum, and Wolfpack at the small-scope minimum. The upper and lower panels report representation distinction and first-action test return, respectively.

\FloatBarrier

\clearpage
\section{Cross-Method Generality under Team-Type Shift}
\label{app:cross_method_type}

\begin{table}[!ht]
\centering
\small
\renewcommand{\arraystretch}{1.20}
\setlength{\tabcolsep}{0pt}
\begin{tabular*}{\textwidth}{@{\extracolsep{\fill}}>{\raggedright\arraybackslash}p{0.19\textwidth}*{3}{>{\centering\arraybackslash}p{0.096\textwidth}}*{3}{>{\centering\arraybackslash}p{0.05\textwidth}}*{3}{>{\centering\arraybackslash}p{0.096\textwidth}}@{}}
\toprule
 & \multicolumn{3}{c}{LBF} & \multicolumn{3}{c}{Navigation} & \multicolumn{3}{c}{Wolfpack} \\
\cmidrule(lr){2-4}\cmidrule(lr){5-7}\cmidrule(l){8-10}
PACT integration
& \multicolumn{1}{c}{small} & \multicolumn{1}{c}{medium} & \multicolumn{1}{c}{large}
& \multicolumn{1}{c}{small} & \multicolumn{1}{c}{medium} & \multicolumn{1}{c}{large}
& \multicolumn{1}{c}{small} & \multicolumn{1}{c}{medium} & \multicolumn{1}{c}{large} \\
\midrule
VAE-GPL $\rightarrow$ VAE-PACT
& \deltaperfstack{$+0.52$}{$(53\%)$} & \deltaperfstack{$+0.40$}{$(21\%)$} & \deltaperfstack{$+0.38$}{$(12\%)$}
& \deltaperfstack{$+0.07$}{} & \deltaperfstack{$+0.07$}{} & \deltaperfstack{$-0.03$}{}
& \deltaperfstack{$+4.36$}{$(4905\%)$} & \deltaperfstack{$+23.37$}{$(2444\%)$} & \deltaperfstack{$+17.12$}{$(608\%)$} \\
PPO $\rightarrow$ PACT-PPO
& \deltaperfstack{$+0.08$}{$(9\%)$} & \deltaperfstack{$+0.17$}{$(6\%)$} & \deltaperfstack{$-0.38$}{$(11\%)$}
& \deltaperfstack{$-0.20$}{} & \deltaperfstack{$-0.07$}{} & \deltaperfstack{$-0.01$}{}
& \deltaperfstack{$-2.82$}{$(29\%)$} & \deltaperfstack{$+6.18$}{$(52\%)$} & \deltaperfstack{$+5.38$}{$(34\%)$} \\
DRQN $\rightarrow$ PACT-DRQN
& \deltaperfstack{$+0.10$}{$(7\%)$} & \deltaperfstack{$+0.12$}{$(5\%)$} & \deltaperfstack{$+0.38$}{$(18\%)$}
& \deltaperfstack{$-0.09$}{} & \deltaperfstack{$+0.06$}{} & \deltaperfstack{$-0.40$}{}
& \deltaperfstack{$+1.54$}{$(47\%)$} & \deltaperfstack{$+9.93$}{$(77\%)$} & \deltaperfstack{$+17.69$}{$(102\%)$} \\
CIAO $\rightarrow$ PACT-CIAO
& \deltaperfstack{$+0.28$}{$(21\%)$} & \deltaperfstack{$+0.48$}{$(33\%)$} & \deltaperfstack{$+0.16$}{$(5\%)$}
& \deltaperfstack{$-0.04$}{} & \deltaperfstack{$-0.13$}{} & \deltaperfstack{$+0.10$}{}
& \deltaperfstack{$+1.60$}{$(243\%)$} & \deltaperfstack{$+15.68$}{$(1114\%)$} & \deltaperfstack{$+22.99$}{$(3642\%)$} \\
\bottomrule
\end{tabular*}
\caption{Cross-method generality under the team-type shift setting. Each cell reports the change in test return after integrating PACT into the corresponding baseline. The signed return difference is shown on the first line and the magnitude of the percentage change in parentheses on the second line. Percentages are omitted for Navigation because its test returns are low and highly variable, making relative changes unstable. Each comparison uses the checkpoint with the highest mean training return across 8 seeds and its corresponding mean test return.}
\label{tab:app_cross_method_generality_type}
\end{table}

\FloatBarrier

Table~\ref{tab:app_cross_method_generality_type} contains 26 positive changes among 36 comparisons. Integrations are mostly positive in LBF and Wolfpack, while Navigation remains mixed because near-zero baselines make relative changes unstable. PACT therefore transfers beneficially across several backbones and teammate-type conditions, but not uniformly.

\end{document}